\documentclass[10pt,twocolumn,letterpaper]{article}

\usepackage[pagenumbers]{cvpr}

\usepackage{cuted}

\usepackage{currfile}

\usepackage{caption}
\usepackage{xspace}
\newcommand{\method}{OmniHMR\xspace}
\usepackage{pifont}

\usepackage{tikz}
\usepackage{multirow}
\makeatletter%
\renewcommand\paragraph{\@startsection{paragraph}{4}{\z@}{1.0ex \@plus .3ex \@minus .2ex}{-1em}{\normalfont\normalsize\bfseries}}
\makeatother
\usetikzlibrary{arrows.meta,positioning,fit,calc,backgrounds}

\definecolor{cvprblue}{rgb}{0.21,0.49,0.74}
\usepackage[pagebackref,breaklinks,colorlinks,allcolors=cvprblue]{hyperref}
\makeatletter\patchcmd{\@maketitle}{\vspace*{12pt}}{\vspace*{2pt}}{}{}\makeatother

\def\confName{CVPR}
\def\confYear{2027}

\title{\method: Non-parametric Human Mesh Recovery\\ across Ages and Anatomies\vspace{-8pt}}%

\author{Agelos Kratimenos$^{1}$ \quad Georgios Chatzichristodoulou$^{2,3}$ \quad Yufu Wang$^{1}$\\
Petros Maragos$^{3,4}$ \quad Kostas Daniilidis$^{1,2}$\\[4pt]
{\normalsize $^{1}$University of Pennsylvania \quad $^{2}$Robotics Institute, Athena RC}\\
{\normalsize $^{3}$HERON -- Hellenic Robotics Center of Excellence, Athena RC \quad $^{4}$National Technical University of Athens}
}

\begin{document}
\maketitle
\begin{strip}
\centering
\includegraphics[width=\linewidth]{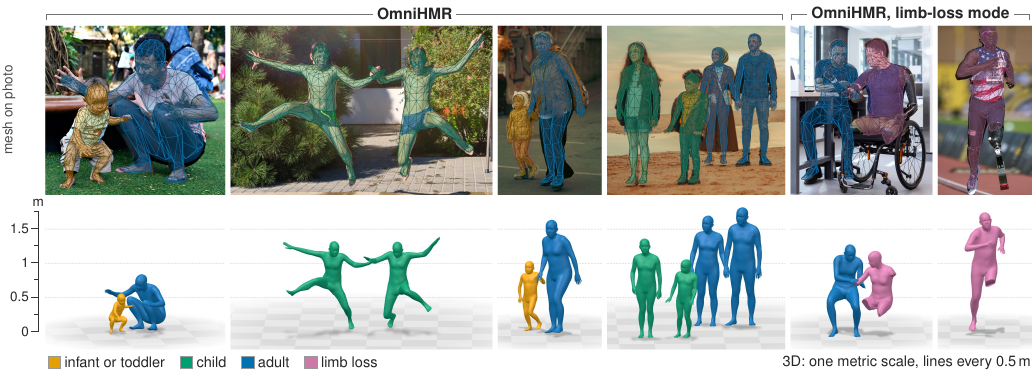}
\captionof{figure}{\textbf{One model for infants, children, adults and people with limb loss.} Top: \method's mesh on
the photograph. Bottom: the same meshes in 3D, at one metric scale, so one ruler holds for every panel.}
\label{fig:teaser}
\end{strip}
\begin{abstract}

Human mesh recovery has matured, but the range of bodies it can represent has not grown with it: infants and toddlers come out at adult size, and people with limb loss are given limbs they do not have. These failures reflect the limitations of regressing a body model’s parameters, which restricts predictions to a predefined family of body shapes typically learned from regular adult scans.
We introduce \method{}, a single-image human mesh recovery network that predicts mesh vertices directly rather than body model parameters. A shared vertex representation allows annotations from infant, child and adult body models to supervise the same network without restricting its predictions to a single model's shape space. Missing limbs are represented by simply omitting the corresponding vertices. The network first localises vertices and identifies missing limbs in the image, and then combines these predictions with image features to estimate metric 3D geometry. We also construct additional training data to improve coverage of infants, young children and people with limb loss, who are underrepresented in existing datasets.
On MINI-RGBD, \method{} recovers infants at the correct scale, while the baselines make them 1.8 to 2.7 times too large. For toddlers in CMU Panoptic, it achieves an MPJPE of 80.1\,mm, compared with 101--206\,mm for the baselines. The method also detects 98\% of missing arms and 100\% of missing legs on the LimbLoss benchmark. On adults, \method{} achieves lower MPJPE than SAM~3D~Body on 3DPW and RICH. Recovering everyone begins with a representation that accommodates differences in age and anatomy.
\end{abstract}
\vspace{-12pt}%
\section{Introduction}
\label{sec:intro}

A 3D body recovered from an ordinary photograph lets a machine measure how a person moves without markers or a
capture studio: robots imitate people filmed with a phone~\cite{allshire2025videomimic,fu2024humanplus}, clinicians
estimate joint loads from smartphone video~\cite{uhlrich2023opencap} and sign language is captured in
3D~\cite{kratimenos2021independent,forte2023sgnify}. Single-image human mesh recovery (HMR) has advanced quickly toward
such uses~\cite{kanazawa2018hmr,goel2023humans4d,black2023bedlam,yang2026sam3dbody}, but its training sets and
benchmarks are dominated by able-bodied adults~\cite{ying2025ldpose}. Several of these uses concern exactly the people
left out: infants' movements are assessed for early signs of neurodevelopmental disorders~\cite{hesse2020learning},
young children are screened for autism from video~\cite{kojovic2021using}, and prosthesis users need their gait
analysed in rehabilitation~\cite{ying2026resihmr,wen2026rsp3d}. HMR has become accurate for the typical adult body; it has
yet to become accurate for everyone it could serve.

Children are not small adults. Their proportions change with age, so a scaled-down adult does not fit an
infant~\cite{hesse2020learning}, and 3D labels with a child's proportions are scarce: pseudo ground truth fits adult
bodies to everyone in a photograph~\cite{patel2025camerahmr}, BEDLAM renders no children~\cite{black2023bedlam}, and
infant data are rendered~\cite{hesse2018computer} or labelled in 2D~\cite{huang2021invariant}, with few real child
captures in 3D~\cite{joo2019panoptic,bravosanchez2026annyfit}. Size adds a further difficulty. A body half as large at half the distance projects to the same image, so a network must infer body size using priors learned from its training data~\cite{sun2022putting}. Training mostly on adults biases these estimates toward adult sizes: three recent methods estimate the infants of SyRIP to be about 1.7\,m tall~\cite{chatzichristodoulou2026aionhmr}. Accurate reconstruction of children requires 3D supervision that captures their proportions across the full range of body sizes.

\begin{table}[t]
\centering
\caption{\textbf{Closest methods: output, inference and tests per population.} LOD6: MHR's 595
vertices~\cite{ferguson2025mhr}. FF: feed-forward; opt: per-image optimisation; video: video diffusion. 3D: real 3D
ground truth; syn: renders; pGT: the paper's own fits; 2D: image labels.}
\label{tab:related}
\scriptsize
\setlength{\tabcolsep}{2pt}
\begin{tabular*}{\columnwidth}{@{\extracolsep{\fill}}l l c cccc@{}}
\toprule
 & & & \multicolumn{4}{c}{tested on} \\
\cmidrule(l){4-7}
Method & output & inference & adults & children & infants & limb loss \\
\midrule
BEV~\cite{sun2022putting} & SMPL+A & FF & 3D & syn+2D & 2D & -- \\
AionHMR~\cite{chatzichristodoulou2026aionhmr} & SMPL-A & FF & 2D & pGT+2D & pGT+2D & -- \\
Multi-HMR+Anny~\cite{bregier2026anny} & Anny & FF & 3D & 3D+syn & -- & -- \\
Anny-Fit~\cite{bravosanchez2026annyfit} & Anny & opt & 3D & 3D+2D & 2D & -- \\
NLF~\cite{sarandi2024nlf} & points & FF & 3D & -- & -- & -- \\
SAM 3D Body~\cite{yang2026sam3dbody} & MHR & FF & 3D & -- & -- & -- \\
AJAHR~\cite{cho2025ajahr} & SMPL & FF & 3D & -- & -- & syn \\
ResiHMR~\cite{ying2026resihmr} & SMPL-X & opt & -- & -- & -- & 2D \\
DuoMo~\cite{wang2026duomo} & LOD6 & video & 3D & -- & -- & -- \\
\midrule
\method & LOD6 & FF & 3D & 3D+2D & syn+2D & 3D+2D \\
\bottomrule
\end{tabular*}
\vspace{-6pt}%
\end{table}%
People with limb loss meet different obstacles. They are rare in pose datasets~\cite{ying2025ldpose}: real images provide only 2D labels, including residual-limb endpoints~\cite{ying2025ldpose,qi2026propose}, and 3D labels come
from synthetic renders~\cite{cho2025ajahr} or six runners with their prostheses~\cite{wen2026rsp3d}. A residual limb can
end anywhere along its length, not only at a joint. Recovering people with limb loss requires an output that lets a limb end at any point and a way to learn its endpoint from 2D labels.

Both challenges are tied to the output representation. A regressor of body-model parameters can only return a body its model can express,
and common models are built from adult scans and assume four limbs~\cite{loper2015smpl,pavlakos2019smplx,ferguson2025mhr}.
These groups are thus handled separately (\cref{tab:related}). Infants get their own model~\cite{hesse2018smil}, children
blends of adult and infant templates~\cite{patel2021agora,sun2022putting} or an all-age model~\cite{bregier2026anny}. For people with limb loss, existing methods retain standard body models, collapsing the missing limb at a joint or cutting it from a fitted intact body~\cite{cho2025ajahr, ying2026resihmr}.
Labels made for one model must be refitted for another.
Methods that predict vertices or surface points~\cite{lin2021metro,sarandi2024nlf,wang2026duomo} avoid parametric constraints but report no results across ages or anatomies. What is missing is a shared output representation that supports supervision across ages, captures body proportions from infancy to adulthood, and allows limbs to be absent.

We address these gaps with \method, a single-image model that predicts vertices rather than body-model parameters. Its output is MHR's 595-vertex coarsest mesh~\cite{ferguson2025mhr}, also used by DuoMo for video~\cite{wang2026duomo}. Fixed barycentric maps transfer SMPL and SMPL-X labels without refitting; SMIL shares SMPL's topology~\cite{hesse2018smil} and reuses its map. Infant, child and adult labels thus supervise one output while retaining their proportions. A missing limb is represented by omitting vertices beyond the residual-limb endpoint, which can lie anywhere along the limb (\cref{fig:teaser}). A Sapiens2 transformer~\cite{khirodkar2026sapiens2} locates body vertices and residual-limb endpoints in the
image, and a second transformer lifts the vertices to metric 3D. We build training data for the bodies adult datasets
miss: infants and young children rendered at growth-standard sizes, children in photographs re-fitted with a child
template, and simulated limb loss. \method predicts the infants of
MINI-RGBD at their true size, where the all-age methods BEV~\cite{sun2022putting} and Multi-HMR trained on
Anny~\cite{baradel2024multihmr,bregier2026anny} make them about 2.5 times too large. It achieves the lowest MPJPE on CMU Panoptic toddlers (80.1\,mm against 101--206\,mm for these two, Anny-Fit~\cite{bravosanchez2026annyfit}
and SAM~3D~Body~\cite{yang2026sam3dbody}). It finds 98\% of missing arms and every missing leg in LimbLoss, and leads
SAM~3D~Body on adults in 3DPW (50.9 \vs 54.8\,mm) and RICH (51.9 \vs 53.7\,mm).
Our contributions are:%
\begin{itemize}
\item \method, to our knowledge the first non-parametric method to recover bodies across ages and anatomies with one
network and one shared vertex output onto which SMIL, SMPL and SMPL-X labels map.
\item A data pipeline addressing gaps in adult-dominated training data: infants and young children rendered at
growth-standard sizes, children in pseudo-labelled photographs re-fitted with a child template instead of an adult body,
simulated limb loss with amputation levels
from real residual-limb annotations, and height-balanced training.
\item Extensive experiments, per population and under one protocol, against parametric, all-age and limb-loss methods:
\method is competitive in every group, and ablations show that the training data dictates body size, while a parametric output needs a template for each
population.
\end{itemize}
\section{Related work}
\label{sec:related}

\paragraph{Human mesh recovery.}
Recovering a 3D body mesh from one image is usually posed as estimating the parameters of a body model, fitted to
detected 2D keypoints~\cite{bogo2016keep,pavlakos2019smplx} or regressed from
pixels~\cite{kanazawa2018hmr,li2022cliff,goel2023humans4d}, hands and face included~\cite{choutas2020expose}. Hybrids
put an optimiser~\cite{kolotouros2019spin} or a learned fitting step~\cite{wang2023refit} in the training loop. Much of
the progress since has come from data. Pseudo ground truth is fitted to 2D-annotated
photographs~\cite{kolotouros2019spin,joo2021exemplar}, edited video~\cite{pavlakos2022multishot} and dense keypoints
under an estimated camera~\cite{patel2025camerahmr}. Renders come with exact
labels~\cite{varol2017surreal,patel2021agora}, and BEDLAM~\cite{black2023bedlam,tesch2025bedlam2} showed that they alone
can train accurate regressors. Other work adds uncertainty, pose tokens, prompts, several people, biomechanical skeletons or
video~\cite{kolotouros2021prohmr,dwivedi2024tokenhmr,wang2025prompthmr,baradel2024multihmr,xia2025hsmr,ye2023slahmr,wang2024tram}. SAM~3D~Body~\cite{yang2026sam3dbody} adds a data engine that mines and annotates
hard images, and regresses the parameters of MHR~\cite{ferguson2025mhr}. Whatever the data, these methods output the
parameters of a body model.

\paragraph{Parametric and non-parametric bodies.}
A body model maps a few shape and pose parameters to a mesh~\cite{anguelov2005scape}, in SMPL~\cite{loper2015smpl}
by linear blend skinning, with sparse or nonlinear shape spaces~\cite{osman2020star,xu2020ghum} and a biomechanical or
decoupled skeleton~\cite{keller2023skel,park2025atlas,ferguson2025mhr}. SMPL-X~\cite{pavlakos2019smplx} adds
hands~\cite{romero2017mano} and face~\cite{li2017flame}, and SUPR~\cite{osman2022supr} the feet. Their shape spaces are learned from
adult scans: SMPL and SMPL-X from CAESAR, of people aged 18 to 65~\cite{robinette2002caesar}, and MHR from scans without
under-age subjects. A parametric output is therefore a body this space contains, always with four limbs, and labels
made for another model must first be fitted to it. Non-parametric methods predict geometry directly. They regress mesh
vertices with a graph network~\cite{kolotouros2019graphcmr} or with transformers that upsample a coarse
mesh~\cite{lin2021metro,lin2021graphormer}, localise joints~\cite{pavlakos2017coarse} or vertex
coordinates~\cite{moon2020i2l} with heatmaps, or predict surface points such as learned markers~\cite{ma2023virtual}. Others lift 2D keypoints to 3D joints~\cite{martinez2017simple},
body-model parameters~\cite{pavlakos2018learning} or a mesh~\cite{choi2020pose2mesh}, so that the lift learns from 3D
bodies without images. NLF~\cite{sarandi2024nlf}, the closest single-image method, localises any point of a canonical
body, which lets it learn from SMPL, SMPL-X and SMPL-H labels together~\cite{sarandi2023learning}. It returns every
point it is asked for, however, so a limb cannot be absent.
DuoMo~\cite{wang2026duomo} detects MHR's 595-vertex coarsest mesh as dense keypoints and diffuses their 3D
motion over a video, with labels mapped by fitted regressors. We predict the same vertex set from a single image and
extend it to all ages and anatomies.

\definecolor{ovHead}{HTML}{F0E442}\definecolor{ovTorso}{HTML}{0072B2}\definecolor{ovLArm}{HTML}{D55E00}
\definecolor{ovRArm}{HTML}{E69F00}\definecolor{ovLLeg}{HTML}{009E73}\definecolor{ovRLeg}{HTML}{CC79A7}
\definecolor{ovSone}{HTML}{E7EFF8}\definecolor{ovSoneD}{HTML}{1F5A8C}
\definecolor{ovStwo}{HTML}{FCEFE1}\definecolor{ovStwoD}{HTML}{A9530F}
\definecolor{ovOut}{HTML}{EAF4E8}\definecolor{ovOutD}{HTML}{3B7A36}
\definecolor{ovTrain}{HTML}{F0F1F3}\definecolor{ovTrainD}{HTML}{4A4F57}
\definecolor{ovAmp}{HTML}{9467BD}\definecolor{ovAmpBg}{HTML}{F6F2FA}
\definecolor{ovInk}{HTML}{2B2F36}
\definecolor{cvA}{HTML}{00224E}\definecolor{cvB}{HTML}{7D7C78}\definecolor{cvC}{HTML}{FEE838}
\providecommand{\ovk}{\mbox{\fontsize{6}{6}\selectfont$k$}}%
\begin{figure*}[t]
  \centering
  \begin{tikzpicture}[x=1mm, y=1mm, inner sep=0pt, color=ovInk,
      font=\sffamily\fontsize{7}{8}\selectfont,
      >={Stealth[length=1.4mm, width=1.1mm]},
      flow/.style={->, line width=0.6pt, ovInk!80},
      feat/.style={->, line width=0.55pt, ovSoneD, dash pattern=on 1.6pt off 1.0pt},
      lab/.style={font=\sffamily\fontsize{7}{8}\selectfont, align=center, inner sep=0.4pt, text=ovInk, anchor=north,
        text height=1.9mm, text depth=0.55mm},
      sub/.style={font=\sffamily\fontsize{6}{7}\selectfont, align=center, inner sep=0.4pt, text=ovInk!80, anchor=north,
        text height=1.6mm, text depth=0.5mm},
      tiny6/.style={font=\sffamily\fontsize{6}{7}\selectfont, inner sep=0.3pt, text=ovInk},
      head/.style={font=\sffamily\fontsize{6.5}{7}\selectfont, inner sep=0.3pt, text=ovInk, anchor=south},
      title/.style={font=\sffamily\footnotesize, anchor=north west, inner sep=0pt},
      region/.style={rounded corners=2.2mm, line width=0.5pt},
      tok/.style={minimum size=1.8mm, rounded corners=0.35mm, draw=white, line width=0.25pt}]

    \begin{scope}[yshift=-1.2mm]
    \fill[ovSone, region] (21.6,40.4) rectangle (62.2,75.4);
    \fill[ovStwo, region] (63.0,40.4) rectangle (134.4,75.4);
    \fill[ovOut, region] (135.2,40.4) rectangle (174.2,75.4);
    \node[title, text=ovSoneD] at (23.0,74.6) {\textbf{Stage 1} \textperiodcentered\ every vertex in 2D};
    \node[title, text=ovStwoD] at (64.4,74.6) {\textbf{Stage 2} \textperiodcentered\ lift to metric 3D};
    \node[title, text=ovOutD] at (136.6,74.6) {\textbf{Output} \textperiodcentered\ placed, metric size};

    \node[anchor=south west] at (0,46.4) {\includegraphics[height=22mm]{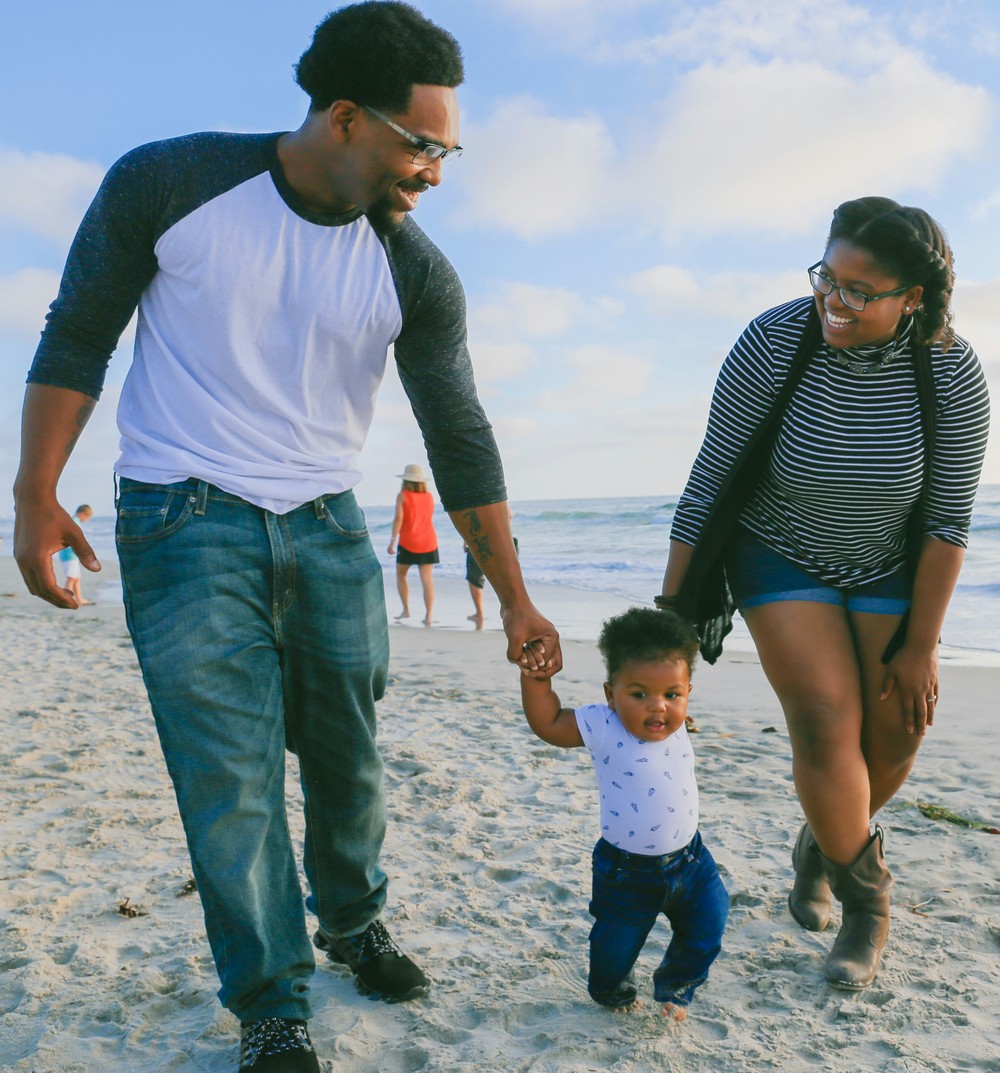}};
    \draw[white, line width=0.35pt, dash pattern=on 1pt off 0.7pt] (0.22,68.32) rectangle (11.55,46.61);
    \draw[white, line width=0.35pt, dash pattern=on 1pt off 0.7pt] (13.46,64.38) rectangle (20.32,48.08);
    \draw[white, line width=1.3pt] (10.66,55.96) rectangle (14.97,47.42);
    \draw[ovSoneD, line width=0.6pt] (10.66,55.96) rectangle (14.97,47.42);
    \node[lab] at (10.25,45.9) {image $I$};
    \node[sub] at (10.25,43.3) {person boxes};

    \fill[ovSoneD!28!white, rounded corners=0.5mm] (23.6,49.8) rectangle (26.6,67.2);
    \fill[ovSoneD!55!white, rounded corners=0.5mm] (23.1,49.3) rectangle (26.1,66.7);
    \fill[ovSoneD, rounded corners=0.5mm] (22.6,48.8) rectangle (25.6,66.2);
    \node[rotate=90, text=white, font=\sffamily\fontsize{6}{7}\selectfont\bfseries, inner sep=0] at (24.1,57.5)
      {Sapiens2-1B ViT};
    \draw[white, line width=1.6pt] (15.02,51.27) -- (22.4,55.0);
    \draw[flow] (15.02,51.27) -- (22.4,55.0);
    \node[anchor=south west] at (28.20,46.4) {\includegraphics[height=22mm]{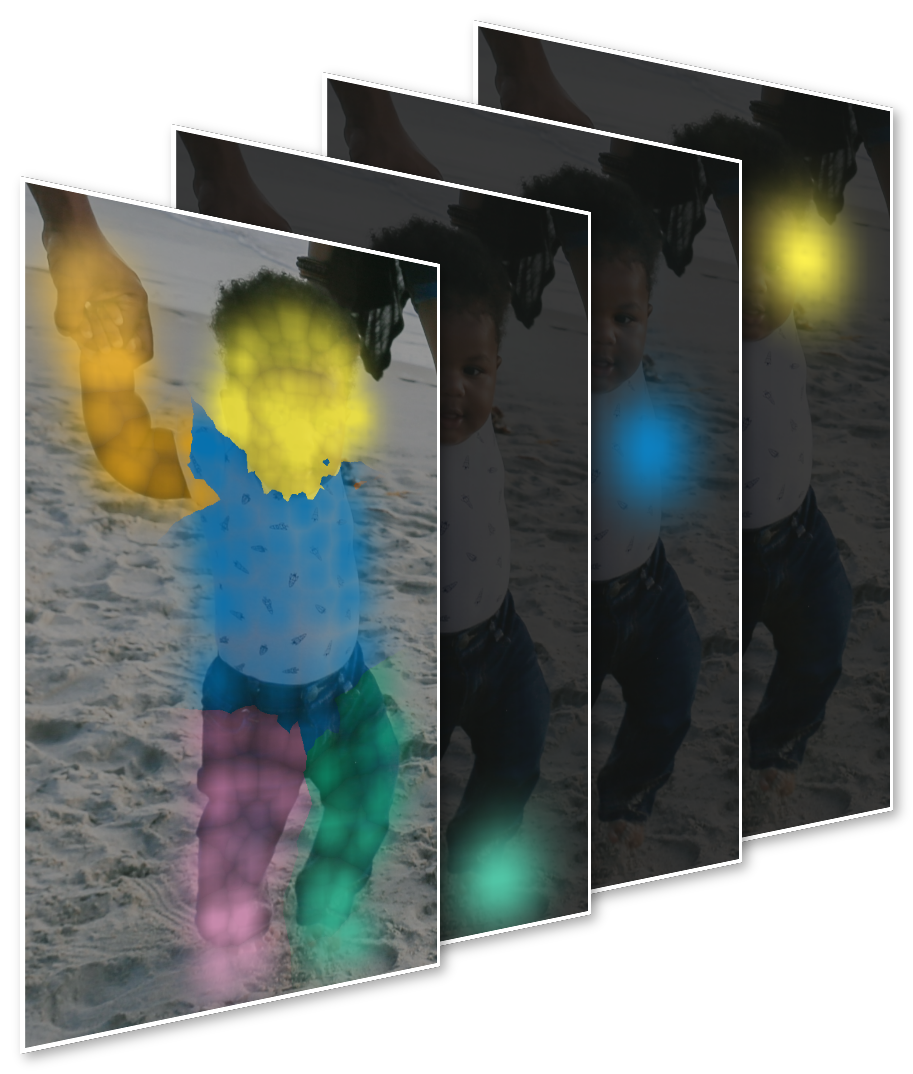}};
    \draw[flow] (26.7,57.4) -- (28.65,57.4);
    \node[lab] at (37.55,45.9) {heatmaps $H_{\ovk}$};
    \node[sub] at (37.55,43.3) {595 vertices + 17 COCO};
    \node[anchor=south west] at (48.60,46.4) {\includegraphics[height=22mm]{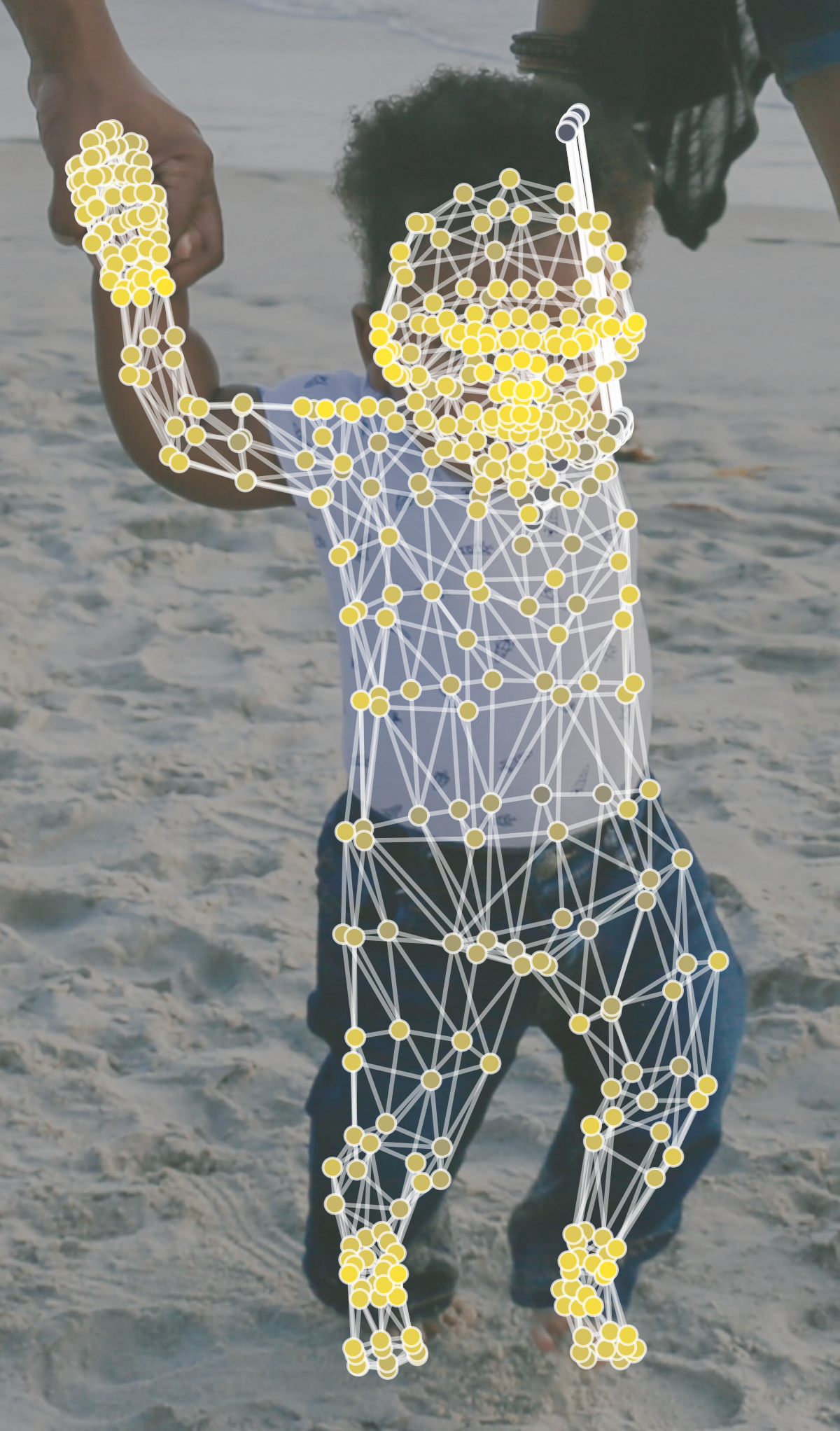}};
    \draw[flow] (46.55,57.4) -- (48.45,57.4);
    \node[lab] at (55.06,45.9) {2D $x_{\ovk}$, $c_{\ovk}$};
    \shade[left color=cvA, right color=cvC, middle color=cvB] (52.3,41.75) rectangle (57.8,42.75);
    \node[tiny6, anchor=east] at (52.0,42.25) {0};
    \node[tiny6, anchor=west] at (58.1,42.25) {1};

    \draw[feat] (25.1,67.3) -- (25.1,69.9) -- (100.9,69.9) -- (100.9,67.3);
    \draw[feat] (74.32,69.9) -- (74.32,67.45);
    \node[tiny6, fill=ovSone, text=ovSoneD, inner sep=0.7pt] at (38.4,69.9) {image features $f_{\ovk}$, $g$};

    \draw[flow] (61.7,60.5) -- (64.4,60.5);
    \node[head] at (65.6,65.05) {2D};
    \node[head] at (68.05,65.05) {$c$};
    \node[head] at (70.1,65.05) {$r$};
    \node[head] at (74.32,65.05) {$f$};
      \fill[ovInk!72] (64.6,63.33) rectangle (65.65,64.67); \fill[ovInk!72] (65.75,63.33) rectangle (66.8,64.67);
      \definecolor{cc}{HTML}{BCAE6C}\fill[cc] (67.5,63.33) rectangle (68.6,64.67);
      \fill[ovInk!30] (69.0,63.33) rectangle (70.05,64.67); \fill[ovInk!30] (70.15,63.33) rectangle (71.2,64.67);
      \foreach \s [count=\j from 0] in {39,78,71,46,25,41,39,32,10,22,40,27,32,23,25,24,28,25,32,15,22,38,34,23,25,29,25,37,30,28,30,26} {\fill[ovSoneD!\s!white] ({71.6+0.17*\j},63.33) rectangle ++(0.172,1.35);}
      \fill[ovInk!72] (64.6,61.58) rectangle (65.65,62.92); \fill[ovInk!72] (65.75,61.58) rectangle (66.8,62.92);
      \definecolor{cc}{HTML}{DBC75A}\fill[cc] (67.5,61.58) rectangle (68.6,62.92);
      \fill[ovInk!30] (69.0,61.58) rectangle (70.05,62.92); \fill[ovInk!30] (70.15,61.58) rectangle (71.2,62.92);
      \foreach \s [count=\j from 0] in {37,64,75,51,28,20,27,29,8,39,33,27,32,28,19,27,29,25,30,19,27,35,34,22,26,30,25,32,31,28,31,29} {\fill[ovSoneD!\s!white] ({71.6+0.17*\j},61.58) rectangle ++(0.172,1.35);}
      \fill[ovInk!72] (64.6,59.83) rectangle (65.65,61.17); \fill[ovInk!72] (65.75,59.83) rectangle (66.8,61.17);
      \definecolor{cc}{HTML}{CFBD62}\fill[cc] (67.5,59.83) rectangle (68.6,61.17);
      \fill[ovInk!30] (69.0,59.83) rectangle (70.05,61.17); \fill[ovInk!30] (70.15,59.83) rectangle (71.2,61.17);
      \foreach \s [count=\j from 0] in {40,74,73,47,22,37,34,30,8,31,38,26,33,23,21,24,27,24,31,14,23,37,37,21,24,28,25,35,31,28,32,27} {\fill[ovSoneD!\s!white] ({71.6+0.17*\j},59.83) rectangle ++(0.172,1.35);}
      \fill[ovInk!72] (64.6,58.08) rectangle (65.65,59.42); \fill[ovInk!72] (65.75,58.08) rectangle (66.8,59.42);
      \definecolor{cc}{HTML}{C4B468}\fill[cc] (67.5,58.08) rectangle (68.6,59.42);
      \fill[ovInk!30] (69.0,58.08) rectangle (70.05,59.42); \fill[ovInk!30] (70.15,58.08) rectangle (71.2,59.42);
      \foreach \s [count=\j from 0] in {40,80,71,45,27,46,40,34,15,20,41,28,30,21,26,24,26,26,34,15,25,29,39,17,24,32,24,36,31,28,30,25} {\fill[ovSoneD!\s!white] ({71.6+0.17*\j},58.08) rectangle ++(0.172,1.35);}
      \fill[ovInk!72] (64.6,56.33) rectangle (65.65,57.67); \fill[ovInk!72] (65.75,56.33) rectangle (66.8,57.67);
      \definecolor{cc}{HTML}{C0B16A}\fill[cc] (67.5,56.33) rectangle (68.6,57.67);
      \fill[ovInk!30] (69.0,56.33) rectangle (70.05,57.67); \fill[ovInk!30] (70.15,56.33) rectangle (71.2,57.67);
      \foreach \s [count=\j from 0] in {39,79,71,48,28,40,37,31,16,30,38,27,32,21,23,24,24,25,34,12,25,34,39,19,24,31,24,34,31,27,31,27} {\fill[ovSoneD!\s!white] ({71.6+0.17*\j},56.33) rectangle ++(0.172,1.35);}
    \node[lab] at (70.82,45.9) {per vertex};
    \node[sub] at (70.82,43.3) {2\,+\,1\,+\,2\,+\,32 = 37};

    \draw[flow] (77.4,60.5) -- (83.4,60.5);
    \node[tiny6, anchor=south] at (80.4,61.0) {group};
    \node[anchor=south west] at (82.1,47.2) {\includegraphics[height=21.5mm]{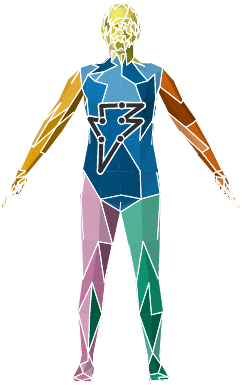}};
    \node[lab] at (88.86,45.9) {119 tokens};
    \node[sub] at (88.86,43.3) {5 vertices each};
    \draw[flow] (94.5,60.5) -- (99.7,60.5);
    \node[tiny6, anchor=south] at (96.8,61.0) {embed};

      \definecolor{tc0}{HTML}{006299}
      \definecolor{tc1}{HTML}{F3E968}
      \definecolor{tc2}{HTML}{E39557}
      \definecolor{tc3}{HTML}{57BFA3}
      \definecolor{tc4}{HTML}{AF6890}
    \begin{scope}[xshift=1.2mm]
    \fill[white, rounded corners=1.0mm, draw=ovStwoD!60, line width=0.45pt] (101.5,50.2) rectangle (109.7,67.4);
    \foreach \i in {0,...,5} {
      \pgfmathtruncatemacro{\sh}{18+11*\i}
      \fill[ovStwoD!\sh!white, rounded corners=0.3mm] ({102.25+1.25*\i},51.4) rectangle ++(0.85,14.8);
    }
    \node[tok, fill=ovInk] at (99.7,66.2) {};
    \node[font=\sffamily\fontsize{6}{6}\selectfont, text=white, inner sep=0] at (99.7,66.3) {$g$};
    \draw[ovInk!35, line width=0.3pt, dash pattern=on 0.6pt off 0.5pt, rounded corners=0.35mm]
      (110.5,65.3) rectangle (112.3,67.1);
    \draw[ovInk!45, line width=0.35pt] (100.6,66.2) -- (101.5,66.2);
    \foreach \i in {0,...,4} {
      \pgfmathsetmacro{\yy}{63.8-2.4*\i}
      \node[tok, fill=tc\i] at (99.7,\yy) {};
      \node[tok, fill=tc\i] at (111.4,\yy) {};
      \draw[ovInk!45, line width=0.35pt] (100.6,\yy) -- (101.5,\yy);
      \draw[ovInk!45, line width=0.35pt] (109.7,\yy) -- (110.5,\yy);
      \draw[ovInk!45, line width=0.35pt] (112.3,\yy) -- (113.0,\yy);
    }
    \draw[ovInk, line width=0.7pt, rounded corners=0.35mm] (98.8,62.9) rectangle (100.6,64.7);   %
    \node[font=\fontsize{7}{7}\selectfont, inner sep=0] at (99.7,52.0) {$\vdots$};
    \node[font=\fontsize{7}{7}\selectfont, inner sep=0] at (111.4,52.0) {$\vdots$};
    \fill[ovStwoD!12, rounded corners=0.5mm, draw=ovStwoD!60, line width=0.45pt] (113.0,50.9) rectangle (115.6,66.7);
    \node[rotate=90, font=\sffamily\fontsize{6}{7}\selectfont, text=ovStwoD!80!black, inner sep=0] at (114.3,58.8)
      {head: 5$\times$3D};
    \node[lab] at (107.4,45.9) {transformer};
    \node[sub] at (107.4,43.3) {6 layers, crop token $g$};
    \end{scope}

    \draw[flow] (117.0,58.6) -- (119.6,58.6);
    \node[anchor=south west] at (119.80,46.4) {\includegraphics[height=22mm]{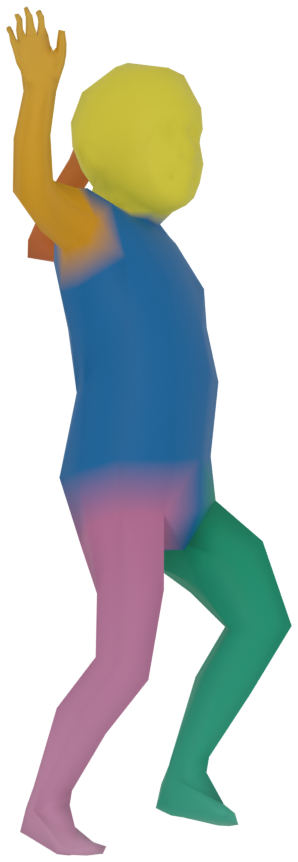}};
    \node[lab] at (123.60,45.9) {mesh $\hat V$};
    \node[sub] at (123.60,43.3) {centred};
    \draw[flow] (127.81,58.6) -- (136.2,58.6);
    \node[font=\sffamily\fontsize{7}{8}\selectfont, anchor=south, inner sep=0.3pt] at (131.8,59.1) {$+t$};
    \node[tiny6, anchor=north, align=center] at (131.75,58.1) {fitted\\[-1.5pt]to the 2D};

    \node[anchor=south west] at (136.4,46.4) {\includegraphics[height=22mm]{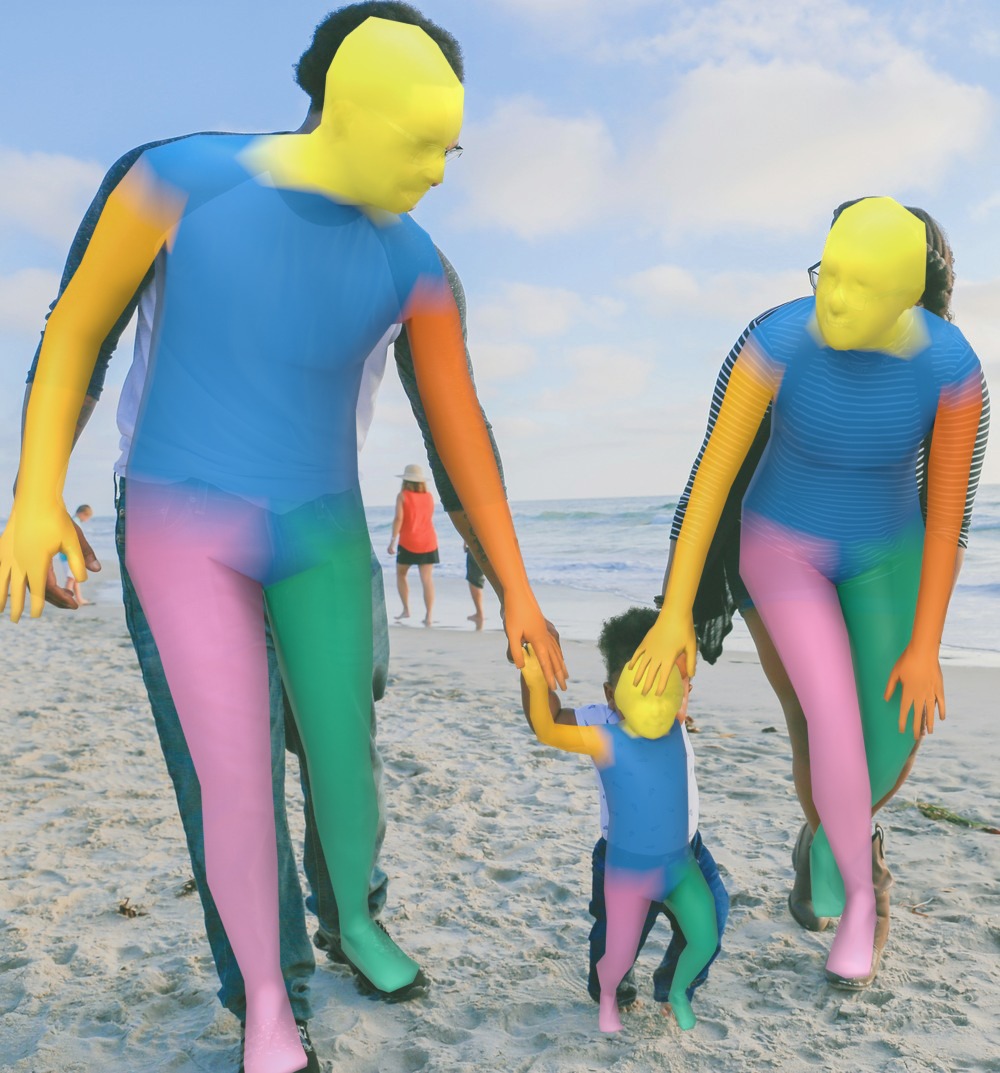}};
    \node[lab] at (146.65,45.9) {mesh $\hat V{+}t$};
    \node[sub] at (146.65,43.3) {each person};
    \node[anchor=south west, inner sep=0] at (158.2,46.9) {\includegraphics[width=15.00mm]{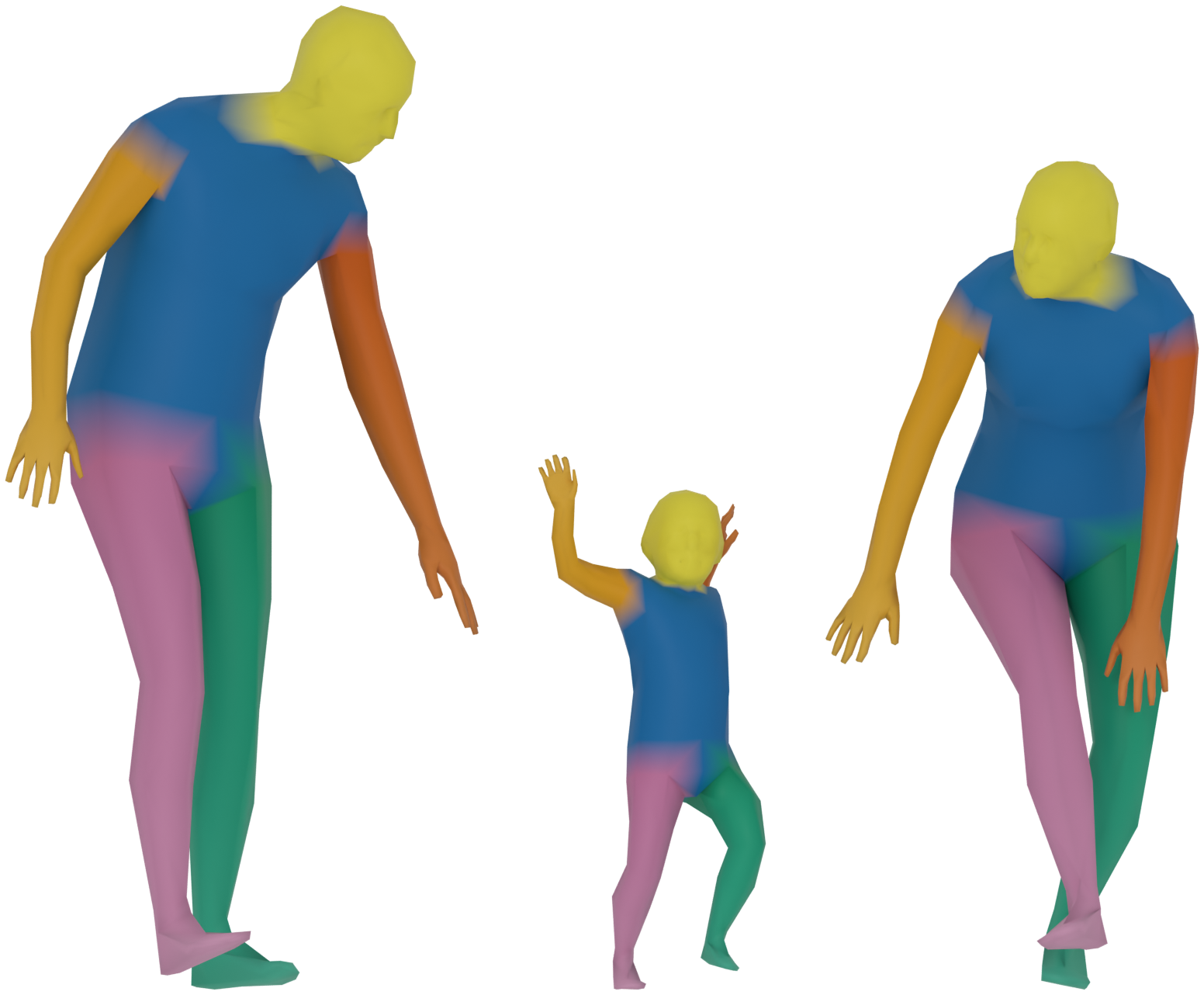}};
    \draw[ovInk!45, line width=0.4pt] (157.8,46.97) -- (173.8,46.97);
    \node[tiny6, anchor=south] at (161.21,59.80) {\textbf{1.76}};
    \node[tiny6, anchor=south] at (166.32,54.21) {\textbf{0.85}};
    \node[tiny6, anchor=south] at (170.81,57.86) {\textbf{1.59}};
    \node[lab] at (165.2,45.9) {one scale};
    \node[sub] at (165.0,43.3) {standing height, m};
    \end{scope}

    \fill[ovTrain, region] (0,0) rectangle (73.0,37.6);
    \node[title, text=ovTrainD] at (1.2,36.8) {\textbf{Training labels} \textperiodcentered\ one vertex space};
    \node[anchor=south west] at (0.6,13.4) {\includegraphics{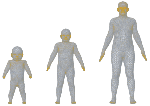}};
    \node[tiny6, anchor=north] at (3.53,13.2) {SMIL};
    \node[tiny6, anchor=north] at (11.73,13.2) {SMPL+kid};
    \node[tiny6, anchor=north] at (21.43,13.2) {SMPL-X};
    \node[tiny6, anchor=north, text=ovInk!80] at (3.53,10.8) {6890};
    \node[tiny6, anchor=north, text=ovInk!80] at (11.73,10.8) {6890};
    \node[tiny6, anchor=north, text=ovInk!80] at (21.43,10.8) {10475};
    \draw[flow] (25.95,22.0) -- node[above=0.5mm, font=\fontsize{7}{8}\selectfont] {$B$} ({29.55+0.2},22.0);
    \node[anchor=south west] at (29.55,13.4) {\includegraphics{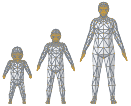}};
    \node[tiny6, anchor=north, text=ovInk!80] at (32.48,13.2) {595};
    \node[tiny6, anchor=north, text=ovInk!80] at (38.99,13.2) {595};
    \node[tiny6, anchor=north, text=ovInk!80] at (47.10,13.2) {595};
    \draw[flow] (51.62,22.0) -- node[above=0.5mm, tiny6] {cut} ({57.60-0.2},22.0);
    \node[anchor=south west] at (57.60,11.0) {\includegraphics{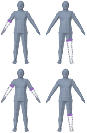}};
    \node[lab] at (13.27,8.1) {label meshes};
    \node[sub] at (13.27,5.5) {own topology, not to scale};
    \node[lab] at (40.58,8.1) {595 LOD6 vertices};
    \node[sub] at (40.58,5.5) {one layout, coarse};
    \node[lab] at (64.20,8.1) {simulated cuts};
    \node[sub] at (64.20,5.5) {dashed: removed};
    \node[sub, text=ovTrainD] at (36.5,2.7) {targets for both stages: 2D (Stage 1), 3D (Stage 2)};

    \fill[ovAmpBg, region] (74.4,0) rectangle (174.2,37.6);
    \draw[ovAmp!70, region] (74.4,0) rectangle (174.2,37.6);
    \node[title, text=ovAmp!80!black] at (75.6,36.8) {\textbf{Missing limbs} \textperiodcentered\ decided per image};
    \fill[ovSone, rounded corners=1.6mm] (88.8,0.8) rectangle (124.6,33.6);
    \fill[ovStwo, rounded corners=1.6mm] (125.4,0.8) rectangle (142.6,33.6);
    \fill[ovOut, rounded corners=1.6mm] (150.8,0.8) rectangle (173.6,33.6);
    \node[title, font=\sffamily\fontsize{6}{7}\selectfont\bfseries, text=ovSoneD] at (89.8,33.0) {Stage 1, limb head};
    \node[title, font=\sffamily\fontsize{6}{7}\selectfont\bfseries, text=ovStwoD] at (126.4,33.0) {Stage 2};
    \node[title, font=\sffamily\fontsize{6}{7}\selectfont\bfseries, text=ovOutD] at (151.8,33.0) {Output};

    \node[anchor=south west] at (75.4,6.0) {\includegraphics[height=24.5mm]{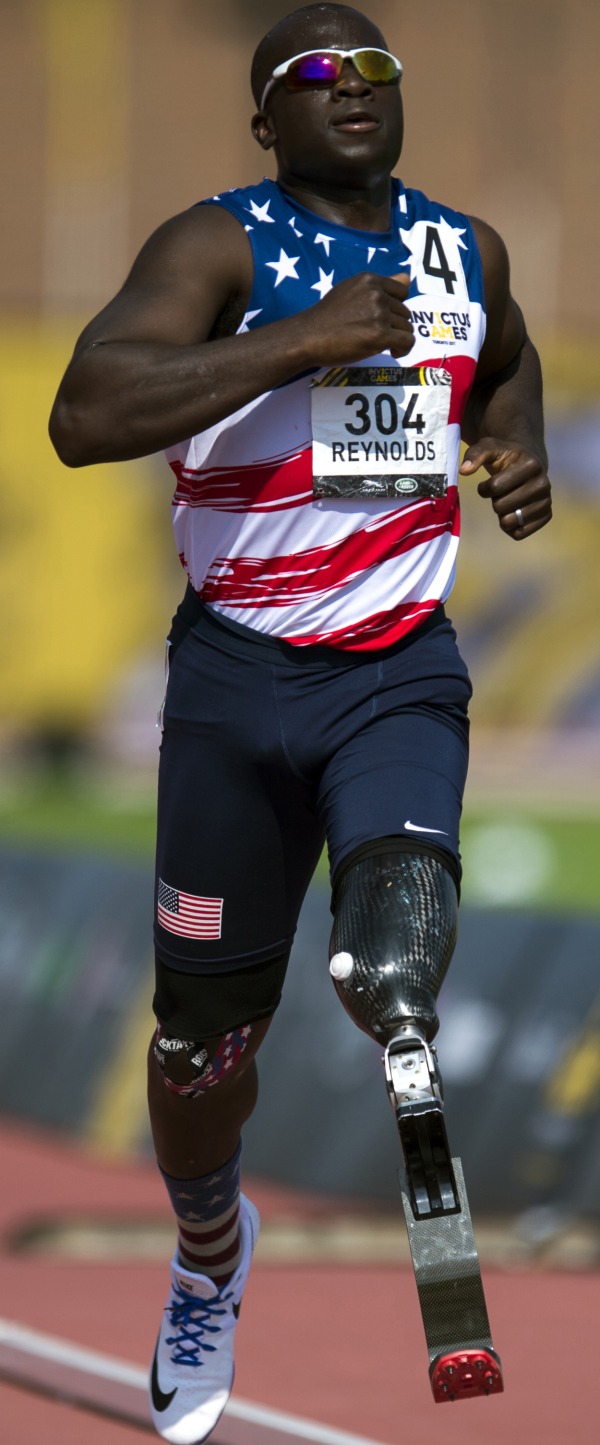}};
    \node[lab] at (80.5,5.6) {image};
    \draw[flow] (85.85,18.25) -- (89.4,18.25);
    \node[anchor=south west] at (89.6,6.0) {\includegraphics[height=24.5mm]{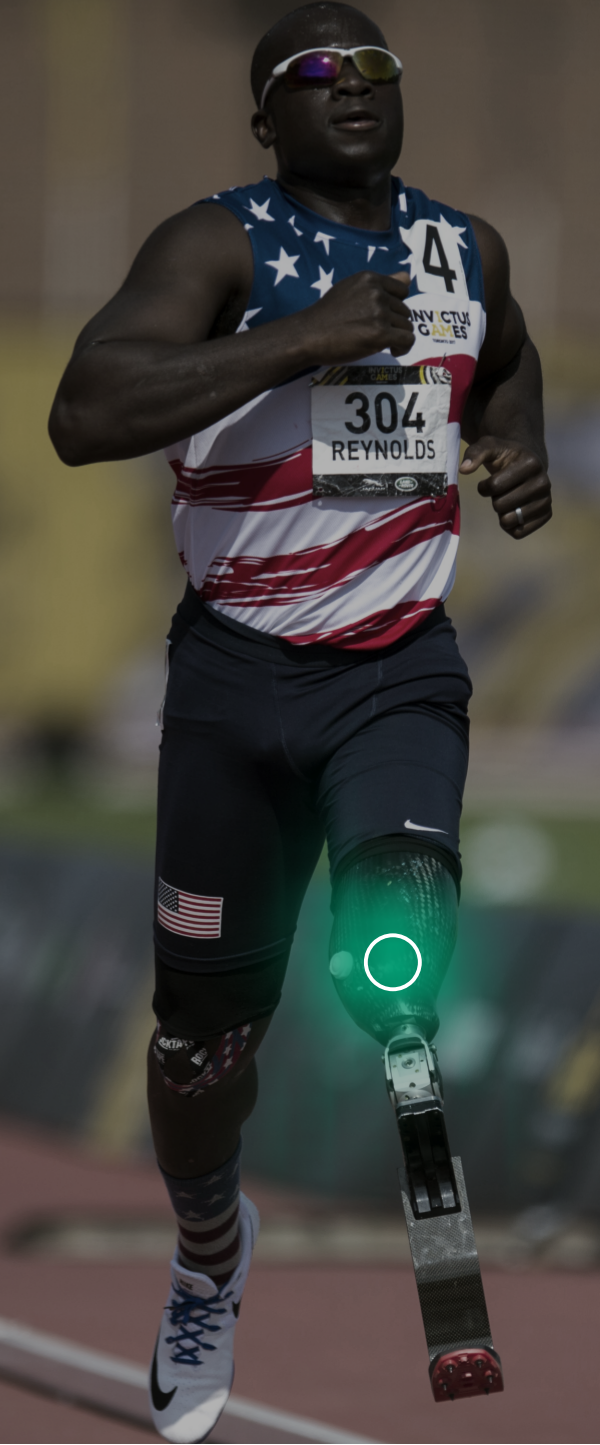}};
    \node[lab] at (94.7,5.6) {residual ends};
    \node[sub] at (94.7,3.0) {8 heatmaps};
    \draw[flow] (100.0,18.25) -- (102.0,18.25);

    \begin{scope}[shift={(105.0,10.6)}]
      \draw[ovInk!60, line width=0.35pt] (0,0) -- (0,16.6);
      \foreach \v/\t in {0/0,8/.5,16/1} {
        \draw[ovInk!60, line width=0.35pt] (-0.5,\v) -- (0,\v);
        \node[tiny6, anchor=east] at (-0.7,\v) {\t};
      }
      \draw[ovInk!60, line width=0.35pt] (0,0) -- (17.4,0);
      \foreach \s/\th/\c/\n/\f [count=\i from 0] in
          {0.0381/0.0904/ovLArm/arm/0, 0.0200/0.0904/ovRArm/arm/0, 0.7520/0.1027/ovLLeg/leg/1, 0.0463/0.1027/ovRLeg/leg/0} {
        \pgfmathsetmacro{\xc}{2.4+4.2*\i}
        \ifnum\f=1
          \fill[\c] (\xc-1.3,0) rectangle (\xc+1.3,{16*\s});
        \else
          \fill[\c!35] (\xc-1.3,0) rectangle (\xc+1.3,{16*\s});
          \draw[\c, line width=0.35pt] (\xc-1.3,0) rectangle (\xc+1.3,{16*\s});
        \fi
        \draw[ovInk, line width=0.45pt, dash pattern=on 0.7pt off 0.45pt] (\xc-1.9,{16*\th}) -- (\xc+1.9,{16*\th});
      }
      \node[tiny6, anchor=north, align=center] at (2.4,-0.4) {L\\[-1.5pt]arm};
      \node[tiny6, anchor=north, align=center] at (6.6,-0.4) {R\\[-1.5pt]arm};
      \node[tiny6, anchor=north, align=center] at (10.8,-0.4) {L\\[-1.5pt]leg};
      \node[tiny6, anchor=north, align=center] at (15.0,-0.4) {R\\[-1.5pt]leg};
      \node[tiny6, anchor=south, align=center, text=ovLLeg!70!black] at (10.8,12.5) {\textbf{cut above}\\[-1.5pt]\textbf{knee}};
    \end{scope}
    \node[lab] at (113.7,5.6) {score per limb};
    \node[sub] at (113.7,3.0) {dashed: threshold};
    \draw[flow] (122.8,18.25) -- (126.4,18.25);

    \node[anchor=south west] at (126.6,6.5) {\includegraphics[height=23mm]{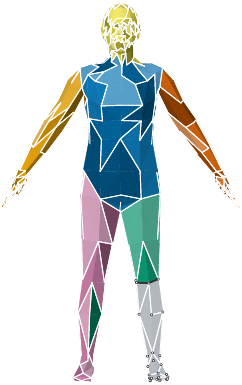}};
    \node[lab] at (133.9,5.6) {absent tokens};
    \node[sub] at (133.9,3.0) {42 of 595 vertices};
    \draw[flow] (141.4,18.25) -- (151.4,18.25);
    \node[tiny6, anchor=south, align=center] at (146.6,18.9) {masked\\[-1.5pt]lift};
    \node[tiny6, anchor=north, text=ovInk!80] at (146.6,17.5) {$+t$};

    \node[anchor=south west] at (151.6,6.0) {\includegraphics[height=24.5mm]{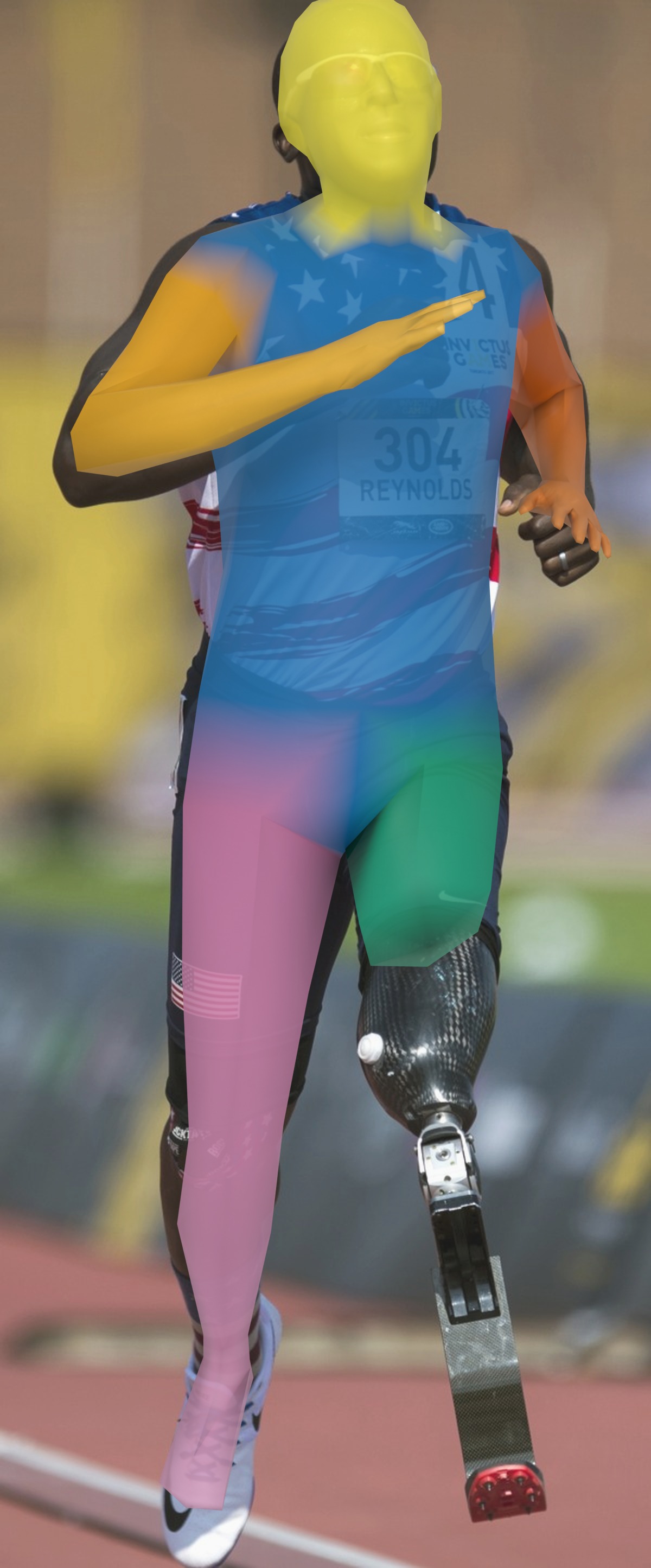}};
    \node[anchor=south west] at (162.6,6.5) {\includegraphics[height=23mm]{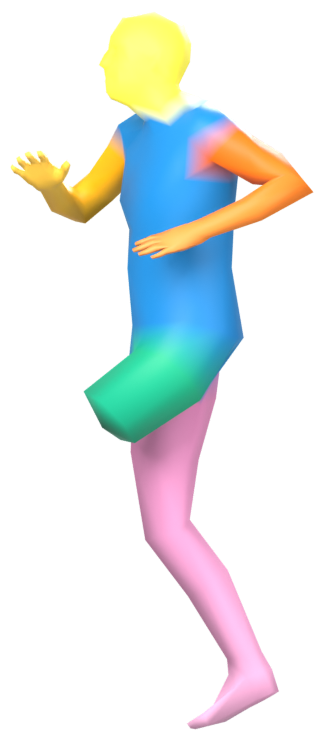}};
    \node[lab] at (162.2,5.6) {mesh without the limb};
    \node[sub] at (162.2,3.0) {front and side};
  \end{tikzpicture}
  \caption{\textbf{Overview of \method.} Top: Stage~1 predicts a heatmap per vertex; Stage~2 lifts the 2D vertices,
    with confidences and features, to a metric mesh that $t$ places in the camera. Bottom left:
    SMIL, SMPL and SMPL-X labels reach the same vertices through fixed barycentric maps. Bottom right: Stage~1 flags a
    missing limb, whose vertices enter Stage~2 as absent tokens and leave the output.}
  \label{fig:overview}
  \vspace{-8pt}%
\end{figure*}%
\paragraph{Bodies outside the adult scans.}
SMIL~\cite{hesse2018smil} learns an infant body in SMPL's topology from RGB-D recordings of infants aged 9 to 18
weeks, but its shape space covers infants only. All-age methods therefore stretch an adult model or build a new one.
AGORA~\cite{patel2021agora} blends SMPL-X toward the SMIL template, and BEV~\cite{sun2022putting} and
AionHMR~\cite{chatzichristodoulou2026aionhmr} regress such a blend, which keeps the adult shape space. Anny~\cite{bregier2026anny} builds an all-age model from artist-designed blendshapes rather than
scans, and regressors learn it from 780k renders. Age also makes size ambiguous, since a small person may be a nearby
child or a distant adult~\cite{sun2022putting,bravosanchez2026annyfit}. BEV learns depth order from weak labels, and
Anny-Fit~\cite{bravosanchez2026annyfit} optimises a whole scene at test time against a vision-language model's age
estimates and metric depth. We use no depth map, no language model and no shared shape space: one network learns the
proportions and sizes of infants, young children and adults from SMIL, child-template SMPL and SMPL-X bodies. Limb loss
has entered mesh recovery only recently, through 2D labels of residual-limb ends~\cite{ying2025ldpose,qi2026propose},
synthetic renders~\cite{cho2025ajahr} and 3D captures of runners with prostheses~\cite{wen2026rsp3d}.
AJAHR~\cite{cho2025ajahr} collapses the lost joints of a parametric body, so a limb can end only at a joint, and
ResiHMR~\cite{ying2026resihmr}, closest to us, fits an intact body to keypoints and residual-limb ends, then cuts it at
those ends. In our vertex output a missing limb is simply absent, wherever it ends, and the rest of the body is
predicted in one pass.
\section{Method}
\label{sec:method}

Given a photograph and a person box, \method returns 595 mesh vertices in metric camera space, without any limb the person lacks (\cref{fig:overview}). \Cref{sec:labels} defines this output, \cref{sec:stages} describes the two prediction stages, and \cref{sec:amputee} explains how missing limbs are detected and removed.

\subsection{One vertex space for every body}
\label{sec:labels}
MHR~\cite{ferguson2025mhr} represents the body surface at seven levels of detail, from 73{,}639 vertices (LOD0) to 595 (LOD6), linked by fixed barycentric maps. We predict the coarsest mesh, $V\in\mathbb{R}^{N\times 3}$ with $N{=}595$, in mean-centred coordinates measured in metres. This mesh retains coarse face, hand, and foot geometry while keeping per-vertex heatmap prediction computationally tractable. We use only MHR's coarsest mesh layout, not its body-model parameters or finer meshes.

Our training labels are SMPL~\cite{loper2015smpl}, SMIL~\cite{hesse2018smil}, or SMPL-X~\cite{pavlakos2019smplx} meshes. We map each mesh to LOD6 using a fixed sparse matrix, $V = B\,V^{\text{src}}$. We build separate matrices for SMPL and SMPL-X from MHR's released barycentric mappings. Each matrix has non-negative entries and rows that sum to one, so every LOD6 vertex is a convex combination of a few source vertices, preserving the labels' metric units and camera frame. SMIL shares SMPL's topology and thus uses the same matrix. Anny meshes are converted to SMPL-X topology using Anny's own regressor~\cite{bregier2026anny}. This conversion requires no refitting between body models: SMIL infants, SMPL young children, and SMPL-X adults all supervise the same vertex representation.

Joints are obtained by a fixed linear mapping, $J = R^{\text{SMPL-X}}\,W V$, where $R^{\text{SMPL-X}}$ is SMPL-X's joint regressor and $W\in\mathbb{R}^{10475\times N}$ upsamples the LOD6 mesh to SMPL-X topology using barycentric weights defined in the rest pose. The rows of $W$ sum to one, preserving translations during upsampling; joint locations are then determined by SMPL-X's regressor. The same construction with a COCO keypoint regressor defined on SMPL's surface yields the 17 COCO keypoints, allowing photographs with only 2D annotations to supervise Stage~1.

\subsection{From pixels to metric vertices}
\label{sec:stages}
\textbf{Stage~1} localises every vertex in the image. It is a Sapiens2-1B vision transformer~\cite{khirodkar2026sapiens2}
with the top-down heatmap head that Sapiens~\cite{khirodkar2024sapiens} uses for keypoints, predicting one heatmap $H_k$
for each of the $N$ vertices, plus 17 for the COCO keypoints, at $180\times320$ from a $720\times1280$ crop around the
person box. Each heatmap is decoded at its maximum, refined to sub-pixel precision~\cite{zhang2020distribution,huang2020devil}
and mapped back to the photograph, giving the 2D position $x_k$ of vertex $k$ and a confidence $c_k$, the height of the
peak.

The target for $H_k$ is a Gaussian with a standard deviation of 6 heatmap pixels at the projection of vertex $k$, and the
loss is the mean squared error over all heatmaps. A vertex hidden by the body or by another person keeps its target:
every surface point has an image location, seen or not, so Stage~1 learns where the back of the body projects as well
as the front. Only vertices outside the photograph or the crop leave the loss. The COCO heatmaps take their targets from
human annotations where they exist and from the regressed keypoints of \cref{sec:labels} on synthetic people, and
photographs labelled only in 2D train these 17 heatmaps alone.

\label{sec:stage2}%
\textbf{Stage~2} lifts the 2D vertices to 3D with a transformer over small patches of the body. The camera intrinsics
turn each $x_k$ into normalised image coordinates $u_k$, the direction of the camera ray through the vertex. Each vertex
brings four inputs: $u_k$, its confidence $c_k$, its position $r_k$ relative to the person, and $f_k$, the Stage-1
backbone feature at $x_k$ reduced to 32 numbers by PCA. The relative position $r_k$ is $u_k$ centred on the median of all
vertices and normalised by their median distance from it. It encodes the shape of the body in the image independently
of the person's position and distance, while $u_k$ keeps where the body is. We split the $N$ vertices into $T{=}119$ fixed groups
$\mathcal{G}_t$ of five neighbours, by size-balanced $k$-means on the template. Each group becomes one token,
$z_t = W[u_k, c_k, r_k, f_k]_{k\in\mathcal{G}_t} + e_t$, where $W$ maps its $5\times37$ inputs to 256 numbers and $e_t$
is a learned embedding of group $t$. One more token carries $g$, the backbone feature averaged over the crop, which
describes the person as a whole. Six transformer layers~\cite{vaswani2017attention}, each with eight attention heads, integrate information across the patch and crop tokens. A linear head maps each group's output token to the 3D coordinates of its five
vertices, giving the mesh $\hat V$. We place $\hat V$ in the camera with the
translation that brings each vertex closest to its camera ray, weighted by its confidence, in closed form
(Supp.). Scaling a body about the camera centre leaves its projection unchanged, so the 2D alone cannot
determine its size. The lifting network infers body size from age-dependent 2D proportions and appearance, using priors learned from training data (\cref{sec:data}).

\begin{table}[t]
\centering
\caption{\textbf{Training data: people per source and height.} People: person instances in the training splits. Heights
come from each 3D label (\cref{sec:sampler}). pGT: bodies fitted to photographs; L: the limb head.
CameraHMR fits: InstaVariety, AI Challenger, COCO and MPII, after the age filter. 22.3k of LDPose's people have limb loss.}
\label{tab:data}
\scriptsize
\setlength{\tabcolsep}{1.5pt}
\begin{tabular*}{\columnwidth}{@{\extracolsep{\fill}}c@{\hspace{2pt}}l c r r r c@{}}
\toprule
 & & & & \multicolumn{2}{c}{height} & \\
\cmidrule(lr){5-6}
 & Source & labels & people & $<$1.10\,m & 1.10--1.50\,m & stage \\
\midrule
\multirow{5}{*}{\rotatebox[origin=c]{90}{\tiny\textit{Synthetic}}}
 & BEDLAM~\cite{black2023bedlam} & 3D & 951k & 0 & 0.5k & 1, 2 \\
 & AGORA~\cite{patel2021agora} & 3D & 107k & 0.6k & 6.9k & 1, 2 \\
 & Anny-One~\cite{bregier2026anny} & 3D & 2.03M & 39.7k & 137k & 1, 2 \\
 & Ours: infants (SMIL) & 3D & 59.8k & 59.8k & 0 & 1, 2 \\
 & Ours: young children & 3D & 71.5k & 60.0k & 11.5k & 1, 2 \\
\midrule
\multirow{3}{*}{\rotatebox[origin=c]{90}{\tiny\textit{Real 3D}}}
 & CameraHMR fits~\cite{patel2025camerahmr} & pGT & 3.02M & 0 & 82.9k & 1, 2 \\
 & H36M, 3DHP, 3DPW~\cite{ionescu2014human36m,mehta2017monocular,vonmarcard2018recovering} & 3D & 346k & 0 & 0.6k & 1, 2 \\
 & Ours: re-fitted children & pGT & 136k & 9.3k & 77.5k & 2 \\
\midrule
\multirow{2}{*}{\rotatebox[origin=c]{90}{\tiny\textit{Real 2D}}}
 & Relative Human~\cite{sun2022putting} & 2D & 15.3k & 0.9k & 2.3k & 1 \\
 & LDPose~\cite{ying2025ldpose} & 2D & 40.3k & -- & -- & L \\
\bottomrule
\end{tabular*}
\end{table}%
Stage~2 is supervised in 3D only. During training, its inputs are the predictions of the frozen Stage~1, not the projected labels. Its loss is a weighted sum of five standard terms, $\mathcal{L} = \mathcal{L}_{\text{V}} +
3\,\mathcal{L}_{\text{J}} + 5\,\mathcal{L}_{\text{lap}} + 0.5\,\mathcal{L}_{\text{edge}} + 0.5\,\mathcal{L}_{\text{n}}$.
$\mathcal{L}_{\text{V}}$ and $\mathcal{L}_{\text{J}}$ are L1 losses on the vertices and on the joints regressed from
them~\cite{kolotouros2019graphcmr,choi2020pose2mesh}. The other three compare Laplacians, edge lengths and face normals,
regularising the surface as a body model would~\cite{wang2018pixel2mesh,choi2020pose2mesh}: smooth, with regular
triangles and oriented faces.

\subsection{Missing limbs}
\label{sec:amputee}
Our output represents different anatomies by leaving out the vertices of each missing limb. Each vertex of the four
limbs has a fixed position $s$ along its limb on the template, continuous from the shoulder or hip ($s{=}0$) through the
elbow or knee ($s{=}1$) and the wrist or ankle ($s{=}2$) to the fingertips or toes ($s{=}3$). A limb that ends at $s_l$
loses every vertex beyond it, and nothing else in the body changes. Since $s$ is continuous, a limb can end at any point
rather than only at a joint, and several limbs can be missing at once.

\begin{figure}[t]
\centering
\includegraphics[width=\linewidth]{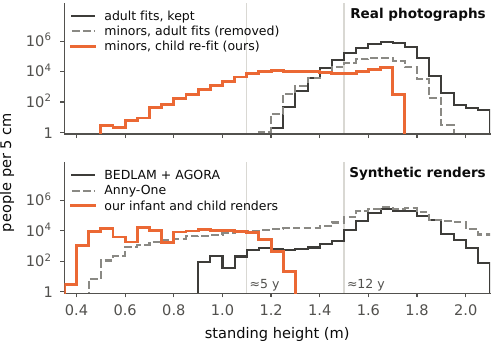}
\vspace{-6pt}%
\caption{\textbf{Training people by height} (log scale). Top: photographed minors with adult fits sit at adult heights,
so we remove them and re-fit some at their true heights. Bottom: besides Anny-One's shrunken adults, few rendered bodies
are below 1.20\,m, and ours fill that range.}
\label{fig:heights}
\vspace{8pt}
  \centering
  \setlength{\tabcolsep}{0.5pt}
  \renewcommand{\arraystretch}{0.5}
  \begin{tabular}{ccc}
    \includegraphics[width=0.327\linewidth]{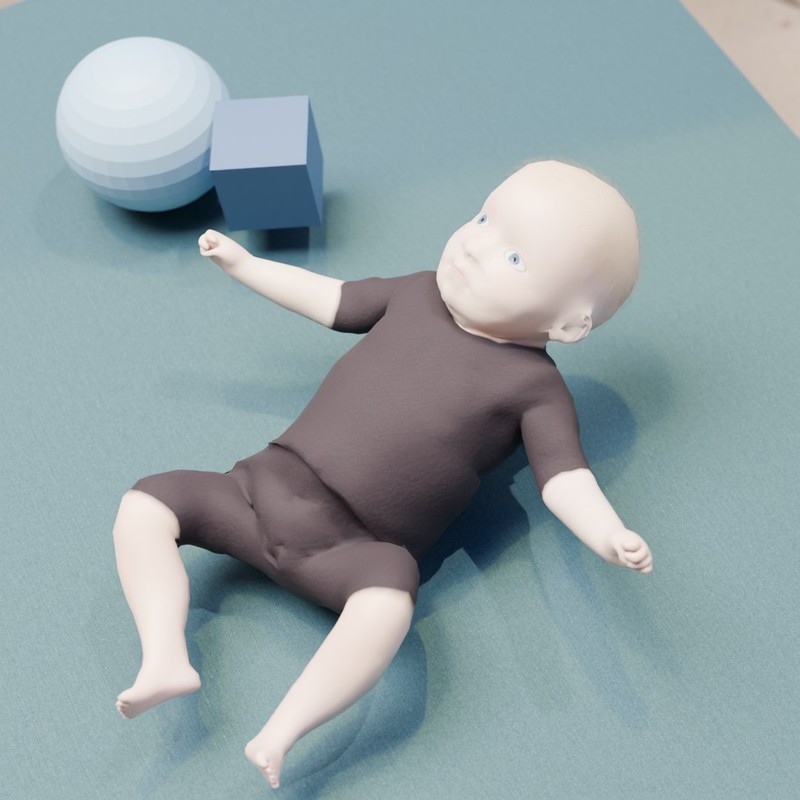} &
    \includegraphics[width=0.327\linewidth]{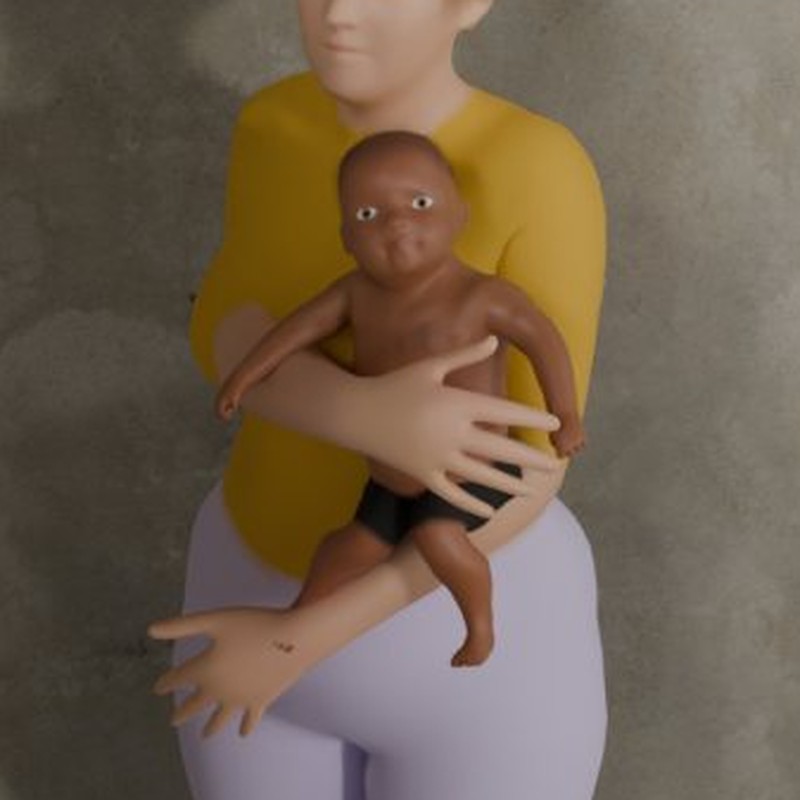} &
    \includegraphics[width=0.327\linewidth]{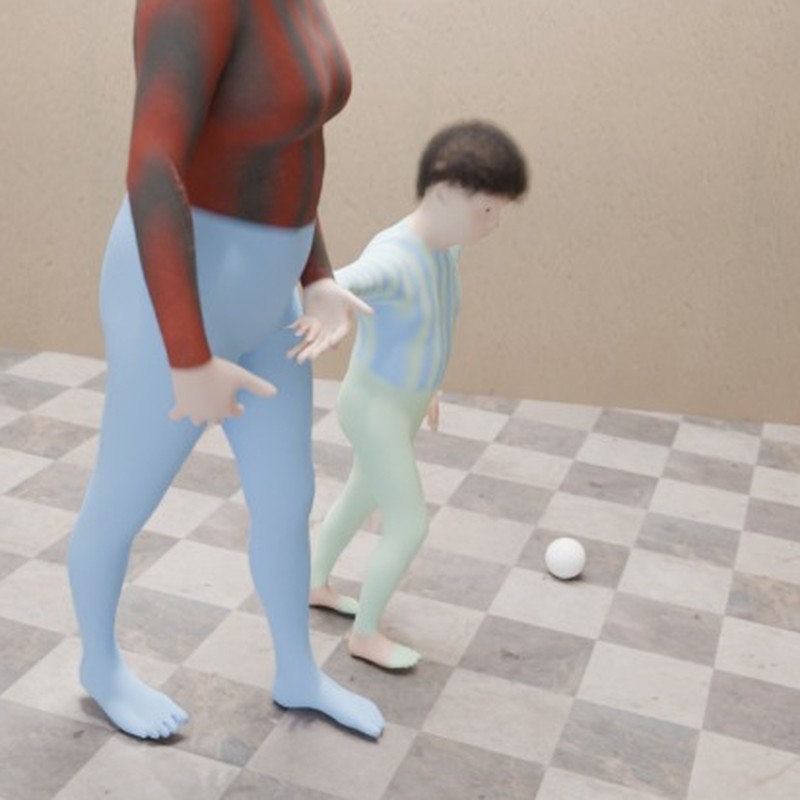} \\
    \scriptsize (a) lying & \scriptsize (b) carried & \scriptsize (c) holding a hand \\
  \end{tabular}
  \vspace{-6pt}%
  \caption{\textbf{Rendered children.} SMIL infants (a, b) and a kid-template child (c), each at a WHO height for its age,
    in a SMIL-prior pose (a) or with an unlabelled adult (b, c).}
  \label{fig:renders}
\end{figure}
Stage~1 decides which limbs are missing and where they end. A decoder head on its frozen backbone learns from the
residual-limb ends annotated in LDPose~\cite{ying2025ldpose}. For each limb, it predicts the probability $p_l$ that the
limb is cut and two heatmaps of its end, one above the elbow or knee and one below. A limb is flagged when
$\sqrt{h_l\,p_l}$ exceeds a threshold set on validation data, one for arms and one for legs, where $h_l$ is the higher
of the two heatmap peaks. The limb then ends at $s_l$, the position of the limb vertex whose 2D lies nearest that peak. The vertices
beyond $s_l$ enter Stage~2 as absent tokens: their inputs are set to zero, a learned vector marks each missing slot, and
$r_k$ is computed over the vertices that remain. The same lift learns to use them from simulated cuts at the levels of
LDPose's residual limbs, with the loss and the translation taken over the existing vertices. If no limb is flagged as missing, the lifting network uses all vertex inputs without any absent tokens.
\section{Training data for every age}
\label{sec:data}

\begin{table*}[t]
\centering
\caption{\textbf{Results on every population.} Errors in mm; size is predicted over true size; PCDR, PCKh and PCK in \%. Every method we run gets the same boxes and MoGe-2 intrinsics, except Anny-Fit. SAM~3D~Body's and NLF's adult and Multi-HMR+Anny's 3DPW and EMDB numbers are published (Supp.). Best in bold; $^\dagger$: trained on the training split; $^\ddagger$: trained on these test sequences.}
\label{tab:ages}
\label{tab:adults}%
\scriptsize
\setlength{\tabcolsep}{1.95pt}
\begin{tabular*}{\textwidth}{@{\extracolsep{\fill}}l cc cc cc c ccc ccc ccc@{}}%
\toprule
 & \multicolumn{2}{c}{Infants} & \multicolumn{2}{c}{Toddlers} & \multicolumn{3}{c}{2D photographs} & \multicolumn{9}{c}{Adults} \\
\cmidrule(lr){2-3}\cmidrule(lr){4-5}\cmidrule(lr){6-8}\cmidrule(lr){9-17}
 & \multicolumn{2}{c}{MINI-RGBD} & \multicolumn{2}{c}{Panoptic} & \multicolumn{2}{c}{Rel.\ Human} & SyRIP
 & \multicolumn{3}{c}{3DPW} & \multicolumn{3}{c}{EMDB} & \multicolumn{3}{c}{RICH} \\
\cmidrule(lr){2-3}\cmidrule(lr){4-5}\cmidrule(lr){6-7}\cmidrule(lr){8-8}\cmidrule(lr){9-11}\cmidrule(lr){12-14}\cmidrule(lr){15-17}
Method & MPJPE$\downarrow$ & size & MPJPE$\downarrow$ & size & PCDR$\uparrow$ & PCKh$\uparrow$ & PCK$\uparrow$
 & MPJPE$\downarrow$ & PA$\downarrow$ & PVE$\downarrow$ & MPJPE$\downarrow$ & PA$\downarrow$ & PVE$\downarrow$
 & MPJPE$\downarrow$ & PA$\downarrow$ & PVE$\downarrow$ \\
\midrule
SAM~3D~Body~\cite{yang2026sam3dbody} & 276.1 & 2.66 & 205.5 & 1.76 & 64.1 & \textbf{80.9} & 71.5
 & 54.8$^\dagger$ & 33.8 & 63.6 & \textbf{61.7} & \textbf{38.2} & \textbf{72.5}
 & 53.7 & 30.9 & 60.3 \\
NLF~\cite{sarandi2024nlf} & 153.7 & 2.11 & [34.3]$^\ddagger$ & [0.99] & 66.4 & 80.2 & 66.3 & 54.9$^\dagger$ & 33.6 & 63.7 & 68.4 & 40.9 & 80.6
 & \textbf{51.0}$^\dagger$ & \textbf{28.7} & \textbf{58.2} \\
BEV~\cite{sun2022putting} & 205.6 & 2.46 & 173.7 & 1.52 & \textbf{68.5} & 71.2 & 23.5
 & 90.2 & 55.1 & 106.1 & 103.7 & 70.7 & 122.7 & 110.8 & 64.0 & 125.1 \\
Multi-HMR+Anny~\cite{baradel2024multihmr,bregier2026anny} & 220.8 & 2.61 & 166.0 & 1.62 & 59.4 & 69.6 & 29.7
 & 71.5 & 41.8 & 83.2 & 71.5 & 48.5 & 83.4 & 80.5 & 49.6 & 90.5 \\
Anny-Fit~\cite{bravosanchez2026annyfit} & 119.7 & 1.81 & 101.1 & 1.26 & 64.4 & 69.9 & 69.8 & 71.4 & 41.8 & 83.4 & 79.4 & 49.9 & 92.0 & 85.4 & 51.1 & 95.4 \\
\midrule
\method & \textbf{16.0} & \textbf{1.00} & \textbf{80.1} & \textbf{1.22} & 63.9 & 79.3 & \textbf{80.1} & \textbf{50.9}$^\dagger$ & \textbf{32.0} & \textbf{59.6} & 70.2 & 39.0 & 81.7 & 51.9 & 31.9 & 59.6 \\
\bottomrule
\end{tabular*}
\end{table*}%
\begin{table}[t]
\vspace{-5pt}%
\centering
\caption{\textbf{Limb loss.} Missing limbs found, cut at the right level, intact ones cut (false), in \%, AUROC; --:
undefined.}
\label{tab:amputee}
\scriptsize
\setlength{\tabcolsep}{1.75pt}
\resizebox{\columnwidth}{!}{%
\begin{tabular}{@{}l cccc cccc cc@{}}
\toprule
 & \multicolumn{8}{c}{LimbLoss, per limb} & \multicolumn{2}{c}{RSP3D, per frame} \\
\cmidrule(lr){2-9}\cmidrule(lr){10-11}
 & \multicolumn{4}{c}{arms} & \multicolumn{4}{c}{legs} & \multicolumn{2}{c}{legs} \\
\cmidrule(lr){2-5}\cmidrule(lr){6-9}\cmidrule(lr){10-11}
Method & found$\uparrow$ & level$\uparrow$ & false$\downarrow$ & AUC$\uparrow$ & found$\uparrow$ & level$\uparrow$ & false$\downarrow$ & AUC$\uparrow$
 & found$\uparrow$ & false$\downarrow$ \\
\midrule
AJAHR~\cite{cho2025ajahr} & 33.3 & -- & 8.4 & .81 & 48.8 & -- & 37.2 & .58 & 51.9 & 51.0 \\
\method & \textbf{98.1} & 79.6 & \textbf{4.7} & \textbf{.991} & \textbf{100.0} & 89.1 & \textbf{16.2} & \textbf{.999}
 & \textbf{100.0} & \textbf{33.1} \\
\bottomrule
\end{tabular}}
\vspace{-8pt}%
\end{table}%
\subsection{What existing data covers}
\label{sec:existing}

\Cref{tab:data} lists every source we train on, each 3D label mapped to the 595 vertices as in \cref{sec:labels}.
Stage~1 also learns from 2D-only photographs, while Stage~2 learns only from 3D labels, which specify metric body size. Adults are plentiful in both kinds of data, but young bodies are not. Over three million person instances in photographs have 3D labels obtained by fitting an adult body model~\cite{patel2025camerahmr}, so children are also assigned adult proportions. After removing these fits (\cref{sec:realdata}), no real-image 3D label represents a body below 1.10\,m, the median height of a five-year-old~\cite{who2006child}. Synthetic coverage is also limited: BEDLAM has no bodies below 1.30\,m~\cite{black2023bedlam}; AGORA includes 8k children among 107k people, few below 1.10\,m~\cite{patel2021agora}. Anny-One contains 40k bodies below 1.10\,m~\cite{bregier2026anny}, but its youngest are scaled-down adults. Their hips sit at half their height, close to its adults' 52\%, whereas an infant's sit at 37\% in
SMIL~\cite{hesse2018smil}. Real children otherwise appear only in Relative Human's 2D labels~\cite{sun2022putting},
0.9k babies and 2.3k kids and teens.

The data therefore has two limitations: children in photographs receive adult-body fits, and bodies below 1.10\,m with correct proportions are scarce. \Cref{sec:realdata} addresses the first, \cref{sec:synth} the second, and \cref{sec:sampler} balances sampling across heights.

\subsection{Real data and the age filter}
\label{sec:realdata}

These fits make each child a shrunken adult, with an adult's head and limbs, and trained on them, our model gave infants adult proportions and size. We therefore remove every person whom a vision-language model,
Qwen3-VL-8B~\cite{bai2025qwen3vl}, confidently calls a minor, or whom an age estimator,
MiVOLO~\cite{kuprashevich2023mivolo}, places under 8 years. On Relative Human's age-labelled
people~\cite{sun2022putting}, this catches 96.3\% of kids and babies and 82.7\% of teens, and drops 9.8\% of adults, a loss we accept to keep the children out. In all, it removes 371k people, 10.9\% of the pool.

Removing them opens a shortcut: every real photograph left shows an adult, so Stage~2, which sees image features,
learns to read real photographs as adult-sized people. Rather than hide the children of these photographs, we re-fit
them with child bodies: the 137k removed people whom MiVOLO places under 18. Each is fitted with SMPL plus the kid template of
AGORA and BEV~\cite{patel2021agora,sun2022putting}, added as one more shape direction,
$\bar T(\beta, \alpha) = T + S\beta + \alpha\,(T_{\text{kid}} - T)$, where $T$ is the adult template, $S$ the shape blendshapes and $T_{\text{kid}}$ the kid template. A prior on $\alpha$
falls with age, from 1 at birth to 0 at 16, moving the body from the kid template's proportions to the adult's. One image
cannot separate size from distance, so the size comes from the age. The body is scaled to the median height for its age
in the WHO and CDC charts~\cite{who2006child,kuczmarski2002cdc}. It is placed on the adult fit's viewing ray, at the
adult's depth times the ratio of the two heights, where it projects to the same size. A prior then holds it near that
height while its pose, shape, $\alpha$ and position fit the keypoints. Their median height drops from 1.63\,m
as adults to 1.41\,m (\cref{fig:heights}, top), and their keypoint error halves.

\begin{figure*}[t]
\centering
\includegraphics[width=\linewidth]{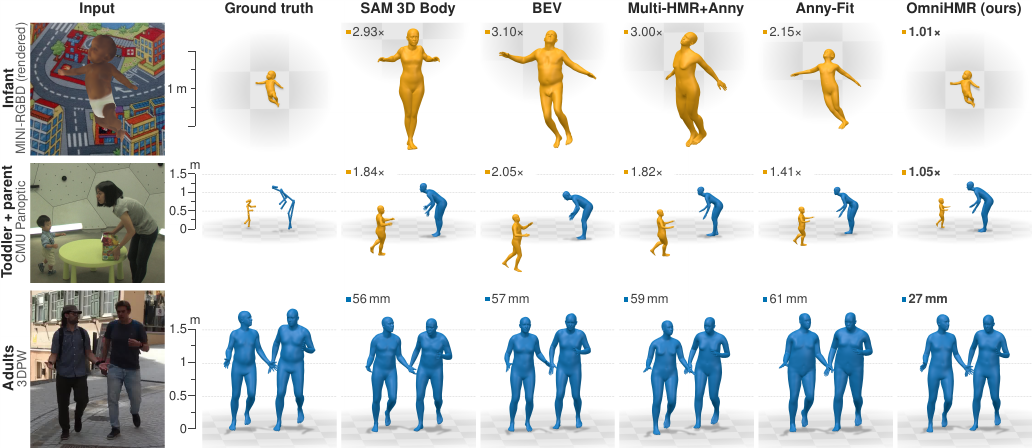}
\caption{\textbf{Test sets with 3D ground truth, from infants to adults} (selected frames; MINI-RGBD renders real infant
motion). Each method's people are drawn where it placed them, seen from the camera at one metric scale per row. Numbers:
this frame's size relative to the ground truth (infant, toddler) and MPJPE in mm (adults); means in \cref{tab:ages}.}
\label{fig:qual_gt}
\vspace{-8pt}%
\end{figure*}%
\subsection{Rendered infants and young children}
\label{sec:synth}

To fill the gap below 1.10\,m, we render small bodies ourselves, following BEDLAM's recipe~\cite{black2023bedlam}:
bodies, poses, scenes and cameras are drawn independently, and every label comes from the rendered mesh
(\cref{fig:renders}). We render 131k images, 59.8k of infants and 71.5k of young children, about 30k per height bin below
1.10\,m (\cref{sec:sampler}; \cref{fig:heights}, bottom). Infants are SMIL bodies~\cite{hesse2018smil} with shape coefficients drawn from a standard normal. About half keep
SMIL's own size, that of infants of two to four months~\cite{hesse2020learning}. The rest are scaled uniformly to the WHO
length~\cite{who2006child} at an age drawn from 5 to 15 months and keep younger proportions, a limitation we accept. Young children, 1 to 6 years, are kid-template bodies
(\cref{sec:realdata}) scaled to the WHO stature~\cite{who2006child,deonis2007development} at an age drawn in that range.

Infants take lying and sitting poses from SMIL's pose prior~\cite{hesse2020learning} and young children mostly BEDLAM's
training motions, and both add 18 hand-written key poses, from tummy time to toddling,
jittered and mirrored. As in real photographs, some renders add an adult who carries the infant or holds
the child's hand, and only the child is labelled. Skin, hair, clothing and scenes vary per image and occlude the body
without changing its labels.

\subsection{Height-balanced sampling}
\label{sec:sampler}

Even with the renders, bodies under 1.50\,m are only 6\% of the 3D labels, and how often each young height is drawn
would depend on the size of each source. Ages cannot balance this, since most rows have none and
Anny-One's own calibration puts 63\% of its bodies at 12 to 18 years, but every 3D label has a size, so we balance by
height.

We measure a body's skeletal size $s$ as the length of its spine, from pelvis to head, plus the mean length of its
legs, from hip to ankle. Bone lengths ignore pose, so a curled-up infant and a standing adult compare by build. We
convert $s$ to a standing height $h = s\,\phi(s)$, where $\phi$, the ratio of the two on bodies at rest, falls
from 1.30 for infants to 1.21 for adults, since more of an infant's height lies in the head above its skeleton, and sort the bodies into nine height bins, 0.15 to 0.20\,m wide from 0.65 to 1.80\,m, plus an
open bin at each end. Both stages draw real and synthetic examples equally often. The bins below 1.50\,m receive fixed
shares, 21\% of all draws together, split among the synthetic sources by the square root of their sizes. Anny-One is
capped at a fifth of each bin below 0.95\,m, where its bodies are scaled-down adults. Relative Human's children have no
height, so each age class takes 5\% of the bins it covers.

\begin{figure}[t]
\centering
\includegraphics[width=\linewidth]{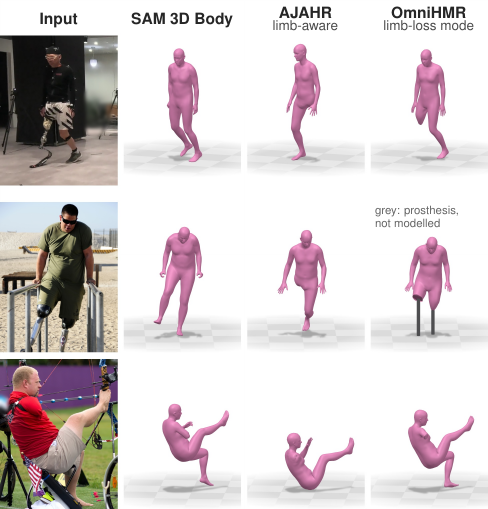}
\caption{\textbf{Limb loss.} Selected RSP3D~\cite{wen2026rsp3d} frames and photos, seen from the camera. SAM~3D~Body
adds missing limbs, AJAHR often cuts intact ones; \method removes only the missing ones.}
\label{fig:qual_limb}
\vspace{-8pt}%
\end{figure}%
\begin{figure*}[t]
\centering
\includegraphics[width=\linewidth]{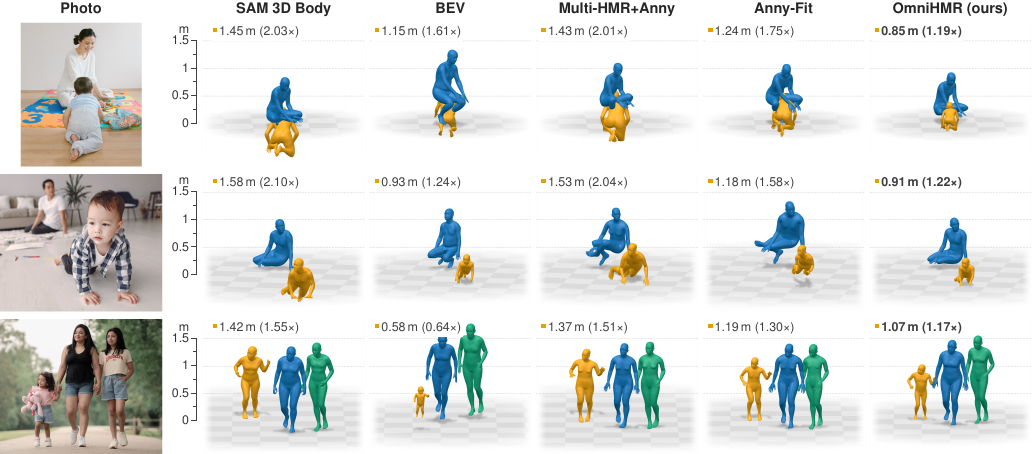}
\caption{\textbf{Photographs.} Selected photos where \method comes closest to the usual size for the child's age. Same
boxes and MoGe-2 intrinsics for every method, seen from the photo's camera at one metric scale. Numbers: the youngest
child's height and, in brackets, its ratio to the WHO median for the age estimated from the photo, a plausibility check,
since our child re-fits follow these charts.}
\label{fig:qual_wild}
\vspace{-8pt}%
\end{figure*}%
\section{Experiments}
\label{sec:exp}

We ask three questions. Does one model recover infants, children and adults at their own sizes? Does it find the
limbs a person does not have (\cref{sec:ages})? And what does each part of the design contribute (\cref{sec:ablation})?

We test infants on MINI-RGBD~\cite{hesse2018computer} and
SyRIP~\cite{huang2021invariant}, toddlers on CMU Panoptic~\cite{joo2019panoptic}, children on Relative
Human~\cite{sun2022putting}, adults on 3DPW~\cite{vonmarcard2018recovering}, EMDB~\cite{kaufmann2023emdb} and
RICH~\cite{huang2022capturing}, and limb loss on LimbLoss~\cite{ying2026resihmr} and RSP3D~\cite{wen2026rsp3d}. We
report MPJPE~\cite{ionescu2014human36m}, PA-MPJPE and PVE in mm, the ratio of predicted to true body size, PCK for 2D
keypoints~\cite{andriluka20142d}, Relative Human's depth-order metric PCDR~\cite{sun2022putting}, and on LimbLoss how
many missing limbs are found and intact limbs cut. Every method we run receives the same person boxes and, unless
\cref{tab:ages} says otherwise, MoGe-2 intrinsics~\cite{wang2025moge2}. Our vertices reach each benchmark's SMPL joints
through one fixed linear map, a barycentric upsampling with a regularised correction fitted once on training meshes and
never on a benchmark, which keeps the predicted position and size. Ground-truth vertices sent through it lose under
2\,mm MPJPE on 3DPW and EMDB, a cost included in our numbers. Protocols, metrics and training settings are in the supplement.

\subsection{Results across populations}
\label{sec:ages}
\label{sec:adults}\label{sec:children}\label{sec:scale}\label{sec:amputee_exp}%
\Cref{tab:ages} sets \method against five baselines. On MINI-RGBD the baselines make
infants 1.8--2.7 times too large, while ours are at true size with 16.0\,mm error. On Panoptic ours cut the
toddler error to 80.1\,mm, against 101--206\,mm for the baselines, but are still 1.2 times too large. A size error is also a depth error, as the translation scales with the body. The baselines in \cref{fig:qual_gt} draw the toddler as tall as its parent, so that much farther away. On Relative Human, BEV orders people in depth
best, and ours matches SAM~3D~Body in depth order and 2D overall (PCKh 79.3 \vs 80.9) but orders babies and kids
better (PCDR 46.6, 61.5 \vs 34.0, 54.0). On SyRIP's infant photos our PCK is highest (\cref{fig:qual_wild}). For adults, ours is on par with SAM~3D~Body: better on 3DPW and RICH, worse on EMDB.

On LimbLoss the limb head finds 98\% of the missing arms and all missing legs, at the right level for 80\% and 89\% of
them, where AJAHR~\cite{cho2025ajahr} finds 33\% and 49\% (\cref{tab:amputee,fig:qual_limb}). On RSP3D's runners, ours
removes the missing leg in every frame and AJAHR in 52\% of them. Both also cut intact legs, in 33\% and 51\% of the frames.

\subsection{Ablations}
\label{sec:ablation}
\begin{table}[t]
\centering
\caption{\textbf{Ablations.} Each row removes (--) or replaces one part of \method. Renders are removed from Stage~2
only. Adults use true intrinsics. Errors in mm; size: predicted over true size.}
\label{tab:ablation}
\scriptsize
\setlength{\tabcolsep}{2.6pt}
\begin{tabular}{@{}l ccc c cc@{}}
\toprule
 & 3DPW & EMDB & RICH & Toddler & \multicolumn{2}{c}{MINI-RGBD} \\
\cmidrule(lr){6-7}
 & MPJPE & MPJPE & MPJPE & MPJPE & MPJPE & size \\
\midrule
\method & \textbf{50.8} & 70.1 & \textbf{50.2} & 80.1 & \textbf{16.0} & \textbf{1.00} \\
\quad -- re-fitted children & 51.4 & 70.5 & 51.9 & 174.7 & 17.7 & 0.97 \\
\quad -- rendered infants, toddlers & 51.2 & 70.0 & 51.3 & 80.0 & 91.9 & 1.68 \\
\quad -- global feature & 52.7 & 71.6 & 52.3 & 77.7 & 19.3 & 1.05 \\
\quad -- image features & 52.1 & 69.5 & 52.9 & \textbf{76.2} & 21.4 & 1.08 \\
\quad -- image features, confidence & 51.7 & \textbf{69.3} & 53.3 & 78.2 & 19.9 & 1.05 \\
\midrule
\quad MLP lift & 56.7 & 70.4 & 58.4 & 85.3 & 23.0 & 1.03 \\
\quad SMPL-X parameters & 51.7 & 71.7 & 53.2 & 100.4 & 68.2 & 1.37 \\
\quad SMPL\,+\,kid parameters & 52.9 & 71.3 & 52.4 & 88.9 & 19.1 & 0.96 \\
\bottomrule
\end{tabular}
\vspace{-8pt}%
\end{table}
\Cref{tab:ablation} removes or replaces one part at a time. Without the re-fitted children, the toddler error rises from
80.1 to 174.7\,mm. Without the rendered infants and toddlers in Stage~2, infants come out 1.68~times too large, at 91.9 against 16.0\,mm. The global feature and the image features matter most for infants: without them, the MINI-RGBD error rises from 16.0 to 19.3 and 21.4\,mm.
These rows keep Stage~1 and the vertex tokens, which learned from every body model through the shared vertices, and
change only the output. Regressing body-model parameters instead of vertices keeps adults close but hurts small bodies. Through SMPL-X, infants
come out 1.37~times too large, at 68.2\,mm, and SMPL with the kid template raises their error to
19.1\,mm. A plain MLP in place of the vertex transformer costs up to 8\,mm on adults and 7 on infants.
\section{Conclusion}
\label{sec:conclusion}

We presented \method{}, a single-image human mesh recovery method that
predicts body geometry rather than body-model parameters. Its shared
vertex representation supports supervision from infant, child and adult
body models and represents missing limbs by omitting the corresponding
vertices. We also create training data by re-fitting children’s body annotations, rendering infants and young children, and simulating limb loss. Together, the representation and training data enable one network to reconstruct bodies across ages and anatomies while remaining competitive with specialised methods.

Future work should expand real-world 3D data to cover a wider range of
bodies, including people of short stature and those using mobility aids.
Obtaining these annotations without fitting a predefined body model
would avoid transferring its representational limits into the training
data. Scene context and information from nearby people could also
improve metric scale estimation, reducing reliance on body-size priors
learned from training.

\section*{Acknowledgments}
\noindent\hangafter=2\hangindent=-\dimexpr0.16\linewidth+8pt\relax
\makebox[0pt][l]{\hspace{\linewidth}\llap{\raisebox{\dimexpr-2\baselineskip+\ht\strutbox\relax}[0pt][0pt]{\raisebox{-\height}{\includegraphics[width=0.16\linewidth,trim=9pt 17pt 9pt 20pt,clip]{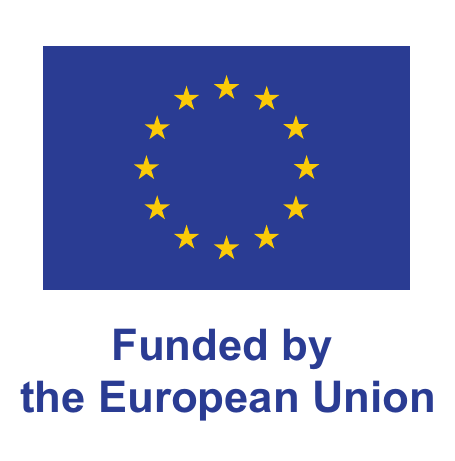}}}}}%
The work of A.~Kratimenos and K.~Daniilidis was supported by \mbox{NSF-FRR-2220868}, \mbox{NSF-IIS-2212433} and
\mbox{ONR-N00014-22-1-2677}. The work of G.~Chat\-zi\-chris\-to\-dou\-lou and P.~Maragos was supported by the European Union under Horizon Europe (grant No.~101136568 -- HERON).\par%
{
    \small
    \bibliographystyle{ieeenat_fullname}
    \bibliography{main}
}

\end{document}